\documentclass[10pt]{article}

\usepackage[letterpaper,margin=1in]{geometry}
\usepackage{times}
\usepackage{authblk}
\usepackage{natbib}
\setcitestyle{authoryear,round,citesep={;},aysep={,},yysep={;}}

\usepackage{graphicx}
\usepackage{xspace}
\usepackage{xcolor}
\usepackage{tabularx}
\usepackage{booktabs}
\usepackage{placeins}
\usepackage{algorithmic}
\usepackage{amsmath,amssymb,bm}
\usepackage{textcomp}
\usepackage{pbox}
\usepackage{makecell}
\usepackage{caption,subcaption}
\usepackage{upgreek}
\usepackage{algorithm}
\usepackage{multirow}
\usepackage{enumitem,soul}
\usepackage{mathtools}
\usepackage{cuted}
\usepackage{url}
\usepackage{hyperref}
\hypersetup{hidelinks}

\usepackage{amsmath,amsfonts,bm}

\def\eqref#1{equation~\ref{#1}}

\def\1{\bm{1}}

\DeclareMathAlphabet{\mathsfit}{\encodingdefault}{\sfdefault}{m}{sl}
\SetMathAlphabet{\mathsfit}{bold}{\encodingdefault}{\sfdefault}{bx}{n}

\title{Understanding Before Forecasting: Multi-City Urban Dynamics Prediction with Vision-Language Model}

\author[1]{Yuhang Liu}
\author[1]{Xinbo Zhao}
\author[1]{Yongxiang Cai}
\author[1]{Zhaohan Xi}
\author[2]{Xin Zhang}
\author[3]{Lei Le}
\author[1]{Yingxue Zhang}

\affil[1]{State University of New York at Binghamton, USA}
\affil[2]{San Diego State University, USA}
\affil[3]{Independent Researcher}

\date{}

\begin{document}

\maketitle

\begin{abstract}

Multi-city urban dynamics prediction requires capturing fine-grained spatial-temporal patterns across heterogeneous cities while effectively transferring knowledge across diverse urban environments. Vision-language models (VLMs), with their large-scale pretraining, multimodal representation, and generalization capabilities, offer a potential opportunity for this task. However, VLMs lack domain-specific knowledge of spatial-temporal urban dynamics and an understanding of flexible prediction tasks that vary in target dynamics, spatial regions and scales, and prediction times. Moreover, heterogeneous city distributions can induce conflicting optimization objectives during joint learning, hindering effective cross-city knowledge sharing.
In this paper, we propose \textbf{UrbanBind}, a unified visual-language framework for multi-city urban dynamics prediction with three tightly coupled components: (i) \emph{QA-Guided Spatial-Temporal Knowledge Grounding}, which adapts a pretrained VLM to urban dynamics and flexible prediction-task semantics through structured question-answering supervision; (ii) \emph{Multi-City Urban Dynamics Encoding}, which explicitly learns spatial-temporal representations across cities, complementing QA-guided grounding with spatial-temporal knowledge and task understanding; and (iii) \emph{Nash-Balanced Multi-City Optimization}, which balances conflicting city-wise updates to shared parameters while preserving city-specific optimization. Extensive experiments on multiple real-world urban dynamics datasets demonstrate the effectiveness of UrbanBind for multi-city forecasting.

\end{abstract}

\section{Introduction}


Urban dynamics prediction aims to forecast the evolution of human activities across urban regions, such as taxi demand, bike usage, and population movement. Accurate prediction of these dynamics is fundamental to a wide range of urban applications, including transportation management, resource allocation, and urban planning~\cite{xie2020urbanflow}. To this end, extensive research ~\cite{wang2019regiontrans,jin2022crosstres,zhang2025tsjt,hao2025stbat} 
has developed urban dynamics prediction models that capture complex spatial dependencies among urban regions and temporal patterns in historical observations. While these models have achieved substantial progress both in individual cities and across multiple cities, they primarily learn urban dynamics from numerical spatial-temporal observations and often rely on task-specific representations and architectures.

Recent advances in vision-language models (VLMs) offer a new paradigm for urban dynamics prediction. By jointly modeling visual and textual information, VLMs provide powerful capabilities for extracting structured patterns from visual representations while leveraging rich semantic knowledge and reasoning capabilities acquired during large-scale pretraining. This creates an opportunity to represent urban dynamics as visual spatial-temporal images and leverage VLMs to understand and predict their evolution \cite{zhong2025timevlm,zhao2026stvlm}. Such a paradigm may move beyond conventional sequence modeling 
~\cite{liu2024itransformer,wang2024timexer,liu2025timer}
by enabling prediction models to capture both the spatial-temporal structure of urban dynamics and the corresponding semantic context.

More importantly, VLMs provide a potential opportunity for multi-city urban dynamics prediction. Cities differ substantially in spatial layouts, grid resolutions, mobility modalities, and flow distributions, while the amount and quality of available data can also vary considerably across cities. Such heterogeneity and data imbalance make it challenging for conventional forecasting models \cite{zhang2024personalized,zhang2025tsjt,hao2025stbat}
to effectively transfer knowledge across cities, particularly to those with limited observations. By treating urban dynamics as images coupled with natural-language task descriptions, VLMs can potentially map heterogeneous urban dynamics into a shared representation space and identify transferable spatial-temporal patterns across cities. Their large-scale pretraining and multimodal representation capabilities further enable knowledge sharing between data-rich and data-scarce cities, providing a promising path toward more robust and generalizable urban dynamics prediction across diverse urban environments.

Despite this potential, effectively leveraging VLMs for multi-city urban dynamics prediction remains challenging:
\textit{(1) Lack of spatial-temporal knowledge of urban dynamics.}
VLMs are primarily pretrained on general-purpose image-text data and thus lack domain-specific knowledge of spatial-temporal urban dynamics and an understanding of flexible multi-city prediction tasks, which may vary in target dynamics, spatial regions and scales, and prediction times. Existing studies have also demonstrated their limitations in interpreting domain-specific heatmaps and numerical spatial information~\cite{chen2025climateiqa,yang2025stvisionllm}.
\textit{(2) Inter-city optimization conflicts.}
Joint multi-city learning can introduce optimization conflicts, as heterogeneous city distributions may produce competing gradients and interfere with each other during training~\cite{zhang2025tsjt,hao2025stbat}.

In this paper, we propose \textbf{UrbanBind}, a unified visual-language framework for multi-city urban dynamics prediction that addresses both challenges. The primary contributions of this paper are summarized as follows:
\begin{itemize}[nosep,leftmargin=*]
\item We formulate multi-city urban dynamics prediction from a visual-language perspective, representing urban dynamics as images and prediction tasks as language descriptions, thereby enabling flexible prediction across diverse cities and tasks.

\item We address the two challenges through three tightly coupled components:
(i) \emph{QA-Guided Spatial-Temporal Knowledge Grounding}, which adapts the VLM to urban dynamics and enhances its understanding of spatial-temporal patterns through pretraining on a set of carefully designed question-answering (QA) tasks; and
(ii) \emph{Multi-City Urban Dynamics Encoding}, which explicitly learns spatial-temporal representations across cities through a dedicated urban dynamics encoder, complementing QA-guided grounding to enhance spatial-temporal knowledge and prediction task understanding. Together, (i) and (ii) address Challenge (1).
(iii) \emph{Nash-Balanced Multi-City Optimization} mitigates inter-city optimization conflicts by balancing city-wise updates to shared parameters while preserving city-specific optimization, directly addressing Challenge (2).

\item Extensive experiments on heterogeneous real-world urban dynamics datasets demonstrate the effectiveness of UrbanBind for multi-city prediction, while further analyses validate its spatial-temporal grounding capability and the contributions of its key components.

\end{itemize}

\section{Preliminaries}
\label{sec:preliminaries}

\par\noindent\textbf{Urban Dynamics Data.}
Let $\mathcal{C}$ denote the set of cities.
For each city $c\in\mathcal{C}$, the urban dynamics observed at time $t$ are
represented as
$\mathbf{X}_{c}^{t}\in\mathbb{R}^{M\times H_c\times W_c}$,
where $M$ is the number of dynamic channels and
$H_c\times W_c$ denotes the city-specific spatial grid.
In this work, $M=2$, corresponding to inflow and outflow.
For each valid forecasting origin $t_i$, we construct a historical--future
window by pairing the preceding $L$ observations with the subsequent $K$
observations.
Specifically, the $i$-th historical input and forecasting target are
\begin{equation}
\mathbf{X}_{c}^{i}
=
[\mathbf{X}_{c}^{t_i-L+1},\ldots,\mathbf{X}_{c}^{t_i}]
\in
\mathbb{R}^{L\times M\times H_c\times W_c},
\qquad
\mathbf{Y}_{c}^{i}
=
[\mathbf{X}_{c}^{t_i+1},\ldots,\mathbf{X}_{c}^{t_i+K}]
\in
\mathbb{R}^{K\times M\times H_c\times W_c}.
\label{eq:dynamics_window}
\end{equation}
We refer to $(\mathbf{X}_c^i,\mathbf{Y}_c^i)$ as the $i$-th
historical--future window and define the dataset of city $c$ as
\begin{equation}
\mathcal{D}_c
=
\{(\mathbf{X}_c^i,\mathbf{Y}_c^i)\}_{i=1}^{N_c},
\end{equation}
where $N_c$ is the number of valid windows constructed from city $c$. 

\par\noindent\textbf{Unified Multi-City Urban Dynamics Prediction.}
Given urban dynamics datasets from multiple cities,
$\mathcal{D}=\{\mathcal{D}_c\}_{c\in\mathcal{C}}$,
our goal is to learn a unified predictor $F_{\Theta}$ that captures
transferable spatial-temporal knowledge while preserving city-specific
dynamics.
For a joint multi-city historical input
$\mathbb{X}=\{\mathbf{X}_c\}_{c\in\mathcal{C}}$, we render the corresponding
urban dynamics maps as visual inputs
\begin{equation}
\mathcal{I}
=
\mathcal{R}(\mathbb{X}),
\end{equation}
where $\mathcal{R}(\cdot)$ denotes the rendering operation that converts the
historical numerical dynamics grids into temporally ordered heatmaps while
preserving each city's native spatial structure ~\cite{liu2023llava,dai2023instructblip}
(Appendix~\ref{app:visual_rendering}).
A task description $\phi_{\mathrm{pred}}$ specifies the forecasting objective,
such as the target dynamics and prediction horizon.
UrbanBind jointly uses the original numerical dynamics $\mathbb{X}$, their
visual representations $\mathcal{I}$, and the forecasting prompt
$\phi_{\mathrm{pred}}$ to predict
\begin{equation}
\{\hat{\mathbf{Y}}_c\}_{c\in\mathcal{C}}
=
F_{\Theta}
\left(
\mathbb{X},
\mathcal{I},
\phi_{\mathrm{pred}}
\right),
\qquad
\hat{\mathbf{Y}}_c
\in
\mathbb{R}^{K\times M\times H_c\times W_c}.
\label{eq:multicity_prediction}
\end{equation}
Each prediction retains the native spatial resolution of its corresponding
city.
\section{Method}
\label{sec:method}
\subsection{Overview}
\label{sec:method_overview}

In this section, we introduce \textbf{UrbanBind}, a unified visual-language framework for
multi-city urban dynamics prediction.
It consists of three components:
(1) \emph{QA-Guided Spatial-Temporal Knowledge Grounding}, which adapts a
pretrained VLM to spatial-temporal urban dynamics data and flexible
task semantics through structured QA supervision
(Section~\ref{sec:semantic_grounding});
(2) \emph{Multi-City Urban Dynamics Encoding}, 
which explicitly learns spatial-temporal representations across cities through a dedicated urban dynamics encoder, enabling cross-city
information exchange. This
complements QA-guided grounding to enhance spatial-temporal knowledge and prediction task 
understanding for VLM
(Section~\ref{sec:dynamics_alignment}); and
(3) \emph{Nash-Balanced Multi-City Optimization}, which balances conflicting
city-wise gradients over shared parameters while preserving city-specific
optimization
(Section~\ref{sec:nash_optimization}).

\subsection{Stage 1: QA-Guided Spatial-Temporal Knowledge Grounding}
\label{sec:semantic_grounding}

Urban dynamics exhibit complex spatial and temporal patterns, including regional
interactions, short-term fluctuations, periodic patterns, and long-term
evolution~\cite{li2024dualtrack}.
Pretrained VLMs provide transferable visual-semantic knowledge from large-scale
image--text pretraining~\cite{radford2021clip}, with demonstrated potential in
urban understanding and mobility-related reasoning
~\cite{huang2024urbanclip,sima2024drivelm,xu2025drivegpt4v2}.
However, generic VLMs are not explicitly grounded in the quantitative
spatial-temporal patterns of urban dynamics or the semantics of flexible
prediction tasks.
We therefore introduce \emph{QA-Guided Spatial-Temporal Knowledge Grounding}
to adapt the VLM through structured question--answering (QA) supervision.
Two types of QA tasks are designed. \emph{Understanding-oriented QA tasks} cover value reading, numerical computation, spatial and temporal reasoning, pattern recognition, and cross-city comparison, aiming to enhance the VLM's understanding of spatial-temporal patterns in urban dynamics. \emph{Prediction-oriented QA tasks} cover future trend prediction, dominant spatial unit prediction, numerical forecasting, and dense-map prediction, aiming to adapt the VLM to diverse and flexible urban dynamics prediction tasks. The complete set of 18 understanding-oriented and 8 prediction-oriented QA tasks is detailed in Appendix~\ref{app:qa_design}.



\begin{figure*}[t]
    \centering
    \includegraphics[width=0.95\linewidth]{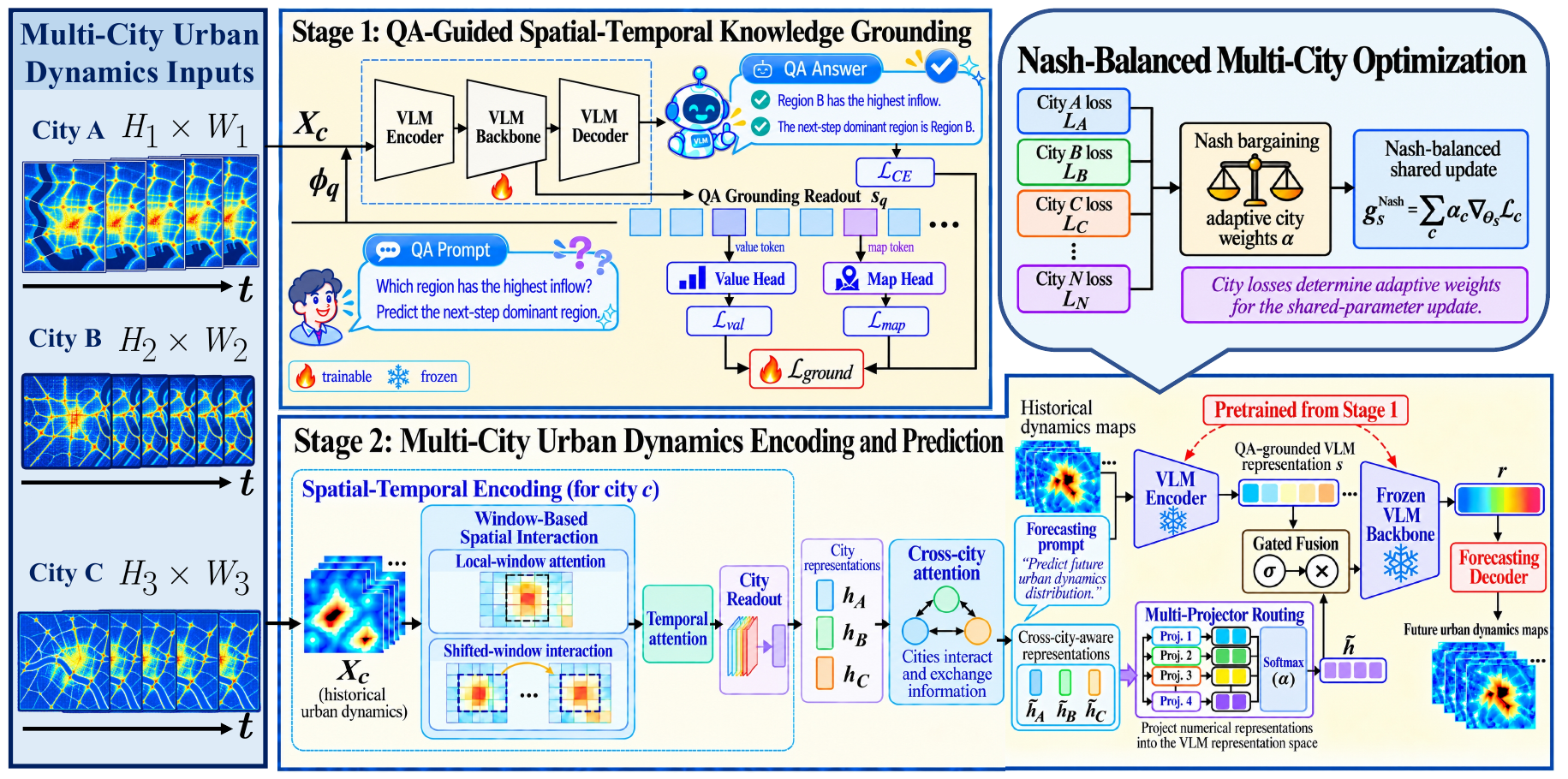}
    \vspace{-2mm}
    \caption{
        Overview of UrbanBind.
        Stage 1 performs QA-Guided Spatial-Temporal Knowledge Grounding to adapt a
        pretrained VLM to urban dynamics and forecasting tasks through structured QA
        supervision.
        Stage 2 integrates the grounded VLM with the multi-city spatial-temporal
        encoder for forecasting.
        The VLM encoder and backbone are frozen, while the remaining modules are
        jointly trained using Nash-Balanced Multi-City Optimization.
    }
    \label{fig:structure}
\vspace{-2mm}
\end{figure*}

Let $q$ index a QA task from the predefined QA set.
For the $q$-th QA task, we convert the corresponding historical urban
dynamics $\mathbf{X}_c$ into visual input $\mathcal{I}_q$, and derive a
natural-language task question $\phi_q$ and its target answer $a_q$.
%
As shown in Figure~\ref{fig:structure} (Stage 1), the VLM is composed of VLM encoder, VLM backbone and decoder. 
We first extract a hidden-state readout tokens $\mathbf{s}_q$ (\emph{i.e.}, intermediate output tokens from the VLM backbone), which summarizes the historical
visual context and task question.
In our QA tasks, some questions require the VLM to produce a specific value or vector as the expected answer, while others require it to generate a dynamics map for a given region (see Appendix~\ref{app:qa_design}). To enable the VLM to effectively handle these different QA tasks, we attach two auxiliary prediction heads to the readout tokens $\mathbf{s}_q$:
\begin{equation}
\hat{\mathbf{y}}_q
=
h_{\mathrm{val}}(\mathbf{s}_q),
\qquad
\hat{\mathbf{Y}}_q
=
h_{\mathrm{map}}(\mathbf{s}_q).
\label{eq:qa_heads}
\end{equation}
The value head $h_{\mathrm{val}}$ predicts scalar or vector-valued numerical targets, while the map head $h_{\mathrm{map}}$ predicts dense future dynamics maps at the native resolution of city $c$. These auxiliary heads are used only during QA-guided grounding to facilitate the VLM's understanding of diverse spatial-temporal patterns and prediction tasks.

%


For QA tasks requiring numerical supervision, let
$\mathcal{Q}_{v}$ denote the set of value-supervised QA tasks.
For each $q\in\mathcal{Q}_{v}$, let
$\mathbf{y}_q\in\mathbb{R}^{d_q}$ denote its scalar- or vector-valued
numerical target, where $d_q$ is the target dimension determined by the
corresponding QA task.
The value loss is defined as
\begin{equation}
\mathcal{L}_{\mathrm{val}}
=
\frac{1}{|\mathcal{Q}_{v}|}
\sum_{q\in\mathcal{Q}_{v}}
\frac{1}{d_q}
\left\|
\hat{\mathbf{y}}_q-\mathbf{y}_q
\right\|_2^2 .
\label{eq:qa_value_loss}
\end{equation}


For QA tasks requiring dense-map supervision, let
$\mathcal{Q}_{m}$ denote the set of map-supervised QA tasks.
For each $q\in\mathcal{Q}_{m}$, let $\mathcal{C}_q$ denote the set of cities
with map targets, and let $\mathbf{Y}_{q,c}$ denote the normalized future
dynamics map of city $c$.
The map loss is defined using element-wise mean squared error (MSE):
\begin{equation}
\mathcal{L}_{\mathrm{map}}
=
\frac{1}{|\mathcal{Q}_{m}|}
\sum_{q\in\mathcal{Q}_{m}}
\frac{1}{|\mathcal{C}_q|}
\sum_{c\in\mathcal{C}_q}
\operatorname{MSE}
\left(
\hat{\mathbf{Y}}_{q,c},
\mathbf{Y}_{q,c}
\right).
\label{eq:qa_map_loss}
\end{equation}


In addition to the numerical and map supervision described above, each QA
task is also supervised through its textual target answer.
Let $\mathcal{A}_q$ denote the positions of the target answer tokens for
task $q$.
We denote  $p_{\psi}$ as the conditional token distribution produced by the
VLM, where $\psi$ represents its trainable grounding parameters.
The autoregressive cross-entropy loss is defined as
\begin{equation}
\mathcal{L}_{\mathrm{CE}}
=
-\frac{1}{N_{\mathrm{tok}}}
\sum_{q\in\mathcal{Q}}
\sum_{\mathrm{pos}\in\mathcal{A}_q}
\log
p_{\psi}
\left(
a_{q,\mathrm{pos}}
\mid
\mathcal{I}_q,\phi_q,a_{q,<\mathrm{pos}}
\right),
\label{eq:qa_ce_loss}
\end{equation}
where $a_{q,\mathrm{pos}}$ denotes the target token at position
$\mathrm{pos}$,
$a_{q,<\mathrm{pos}}$ denotes the preceding target tokens, and
$N_{\mathrm{tok}}
=
\sum_{q\in\mathcal{Q}}|\mathcal{A}_q|$
is the total number of supervised answer tokens.

The overall QA grounding objective is
\begin{equation}
\mathcal{L}_{\mathrm{ground}}
=
\mathcal{L}_{\mathrm{CE}}
+
\lambda_v\mathcal{L}_{\mathrm{val}}
+
\lambda_m\mathcal{L}_{\mathrm{map}}.
\label{eq:grounding_loss}
\end{equation}


During QA grounding, we freeze the pretrained vision tower and
base language-model parameters while optimizing the vision-language
merger, language-side LoRA adapters, and auxiliary prediction heads.
After grounding, the auxiliary heads are discarded, and the
QA-grounded VLM encoder and backbone are retained and frozen
for downstream forecasting in Section~3.3.



\subsection{Stage 2: Multi-City Urban Dynamics Encoding and Prediction}
\label{sec:dynamics_alignment}

QA-guided grounding equips the VLM with general spatial-temporal knowledge of urban dynamics, such as comparing flow magnitudes, identifying high- and low-demand regions, recognizing increasing or decreasing trends, detecting periodic patterns, and reasoning about spatial and temporal variations (see Appendix~\ref{app:qa_design}). However, complex region-wise spatial dependencies, fine-grained temporal patterns, and cross-city relationships remain difficult to fully capture through QA tasks alone. We therefore introduce a dedicated multi-city urban dynamics encoder to explicitly learn spatial-temporal representations across cities and facilitate cross-city information exchange. Recent multimodal and language-based forecasting methods have similarly highlighted the complementary role of explicit numerical modeling~\cite{zhong2025timevlm,jin2024timellm}. 
The resulting representations complement QA-guided grounding by providing fine-grained and cross-city spatial-temporal information, further enhancing the VLM's understanding of urban dynamics and flexible prediction tasks.



\subsubsection{Multi-City Urban Dynamics Encoder}

Urban dynamics exhibit complex spatial-temporal dependencies, where regional
activities interact across space and evolve continuously over time
~\cite{zhang2017stresnet,yuan2025urbandit}.
As shown in Figure~\ref{fig:structure} (Stage 2), given a specific historical urban dynamics window $\mathbf{X}_c^i
=
[\mathbf{X}_{c}^{t_i-L+1},\ldots,\mathbf{X}_{c}^{t_i}]
\in
\mathbb{R}^{L\times M\times H_c\times W_c}$, we first model
spatial patterns within each dynamics map $\mathbf{X}_{c}^{\tau}$, where $\tau\in\{t_i-L+1,\ldots,t_i\}$,  and then capture their temporal
evolution across the $L$ maps within the $i$-th window.
Each city first goes through an independent dynamics encoder to preserve its native spatial
structure and city-specific dynamics.



\textbf{Spatial-Temporal Encoding.} To first capture the spatial patterns of maps
in the $i$-th window $\mathbf{X}_c^i$,
at each time step $\tau$, every grid cell in the map $\mathbf{X}_c^\tau$ is retained
as one spatial token.
Let $P_c$ denote a city-specific $1\times1$ projector that maps the $M$
dynamics channels to a $d$-dimensional feature space,
a map $\mathbf{X}_c^\tau$ can be represented with a general spatial representation:
$\mathbf{E}_c^\tau
=
P_c(\mathbf{X}_c^\tau)
\in\mathbb{R}^{H_c\times W_c\times d}$.
%
%
We further model more detailed spatial patterns and interactions in two successive steps based on the general $\mathbf{E}_c^\tau$.
First, to capture the local spatial patterns within a window,
we apply the city-specific
self-attention $\operatorname{Attn}_{\mathrm{win}}^{c}$ within each non-overlapping window,  
yielding the local spatial representation
$\mathbf{A}_c^\tau
=
\operatorname{Attn}_{\mathrm{win}}^{c}(\mathbf{E}_c^\tau)
\in\mathbb{R}^{H_c\times W_c\times d}$.
Second, we shift all the maps within the $i$-th window by $\delta$ grid cells spatially to get a new $(i+1)$-th window, where $\delta$ denotes the
shift size, so that the maps in $i$-th window are overlapped with the ones in the new window. We then apply self-attention to the shifted new window: 
$\mathbf{U}_c^\tau
=
\operatorname{Attn}_{\mathrm{shift}}^{c}(\mathbf{A}_c^\tau)
\in\mathbb{R}^{H_c\times W_c\times d}$. $\mathbf{U}_c^\tau$ captures both local and cross-window spatial interactions.



Next, to model temporal evolution within the $i$-th window, we apply self-attention $\operatorname{Attn}_{\mathrm{tmp}}^{c}$ to the representations $\mathbf{U}_{c}^{\tau}$ over the
$L$ historical steps within the window
:
$\mathbf{V}_{c}
=
\operatorname{Attn}_{\mathrm{tmp}}^{c}
(\mathbf{U}_{c}^{\tau})
\in\mathbb{R}^{L\times H_c\times W_c\times d}$. 



\textbf{Cross-City Interaction.}
To enable cross-city interaction, we first aggregate the
spatial-temporal representation $\mathbf{V}_c$ into a fixed-size city-level
representation $\mathbf{h}_{c}
=
\operatorname{Attn}_{\mathrm{read}}^{c}(\mathbf{V}_{c})
\in\mathbb{R}^{d}$, where
$\operatorname{Attn}_{\mathrm{read}}^{c}$ is the city-specific
readout attention that aggregates information across spatial locations and
historical steps. 
The resulting city representations provide a common interface for cross-city
interaction.
We stack them as
$\mathbf{H}=[\mathbf{h}_c]_{c\in\mathcal{C}}
\in\mathbb{R}^{|\mathcal{C}|\times d}$.
Let $\operatorname{Attn}_{\mathrm{city}}$ denote self-attention applied along
the city dimension.
The cross-city-aware representations are obtained as
$\widetilde{\mathbf{H}}
=
\operatorname{Attn}_{\mathrm{city}}(\mathbf{H})
\in\mathbb{R}^{|\mathcal{C}|\times d}$, where
$\widetilde{\mathbf{H}}=\{\widetilde{\mathbf{h}}_c\}_{c\in\mathcal{C}}$ is the set of city-specific representations.


\subsubsection{Combining the Encoder with VLM for Final Prediction}
To perform multi-city urban dynamics prediction, we integrate the QA-grounded VLM encoder learned in Section 3.2, the spatial-temporal encoder introduced in Section 3.3.1, and the QA-grounded VLM backbone as follows. 

First, with the QA-grounded VLM encoder $\mathcal{E}_{\mathrm{QA}}$ frozen, we feed the historical dynamics maps $\mathcal{I}$ and forecasting prompt $\phi_{\mathrm{pred}}$ into $\mathcal{E}_{\mathrm{QA}}$ to obtain a task-aware urban dynamics representation:
$\mathbf{s}
=
\mathcal{E}_{\mathrm{QA}}(\mathcal{I},\phi_{\mathrm{pred}})
\in\mathbb{R}^{d_v}$.
The representation $\mathbf{s}$ captures task-aware spatial-temporal knowledge relevant to the current multi-city forecasting task.

In parallel, the cross-city-aware representations
$\{\widetilde{\mathbf{h}}_c\}_{c\in\mathcal{C}}$
learned from spatial-temporal encoder in Section 3.3.1 
explicitly capture spatial-temporal and cross-city patterns, complementing the representation $\mathbf{s}$ produced by $\mathcal{E}_{\mathrm{QA}}$.
To ensure $\{\widetilde{\mathbf{h}}_c\}_{c\in\mathcal{C}}$ can be aligned with $\mathbf{s}$ in the 
VLM representation space 
successfully,
we introduce a VLM-conditioned
multi-projector mechanism: 
The cross-city representations
$\{\widetilde{\mathbf{h}}_c\}_{c\in\mathcal{C}}$
are first concatenated into a joint multi-city representation.
A linear projection then maps the concatenated representation from
$\mathbb{R}^{|\mathcal{C}|d}$ to the VLM feature dimension $d_v$, yielding
$\mathbf{h}_0\in\mathbb{R}^{d_v}$.
We subsequently apply a set of projectors
$\{R_j\}_{j=1}^{J}$ to $\mathbf{h}_0$.
Each projector produces a candidate representation
$\mathbf{p}_{j}
=
\mathbf{h}_{0}
+
R_j(\mathbf{h}_{0})$,
where $j=1,\ldots,J$.
Let $f_{\pi}$ denote a lightweight routing network that takes the
QA-grounded VLM representation $\mathbf{s}$ and
$\mathbf{h}_0$ as inputs, and let
$\boldsymbol{\pi}\in\mathbb{R}^{J}$ denote the resulting normalized projector
weights,
the routing and aggregation are defined as
$\boldsymbol{\pi}
=
\operatorname{softmax}
\left(
f_{\pi}(\mathbf{s},\mathbf{h}_0)
\right),
\widetilde{\mathbf{h}}
=
\sum_{j=1}^{J}
\pi_j\mathbf{p}_{j}$.


We further integrate 
$\widetilde{\mathbf{h}}$ with the QA-grounded VLM representation
$\mathbf{s}$ through feature-wise gated fusion.
Let $\mathbf{g}\in(0,1)^{d_v}$ denote the feature-wise gate produced by a
lightweight sigmoid gating network conditioned on $\mathbf{s}$ and
$\widetilde{\mathbf{h}}$, and let $\odot$ denote element-wise multiplication.
The fused representation is
$\mathbf{z}
=
(1-\mathbf{g})\odot\mathbf{s}
+
\mathbf{g}\odot\widetilde{\mathbf{h}}$.
The gate adaptively balances the QA-grounded VLM representation and projected
$\widetilde{\mathbf{h}}$ at each feature dimension.
Next, $\mathbf{z}$ goes through the frozen VLM backbone producing 
$\mathbf{r}
=
\overline{\mathcal{T}}
(\mathbf{z})
\in\mathbb{R}^{d_v}$.

For each city $c$, let $F_{\mathrm{dec}}^{c}$ denote the city-specific
forecasting decoder, which takes the VLM representation $\mathbf{r}$
and historical dynamics $\mathbf{X}_c$ as inputs.
To retain historical flow information, the decoder constructs
a baseline forecast through a learned weighted combination of
historical flow maps. It then predicts residual corrections
to capture future deviations and adds them to the baseline.
The final prediction is
$\hat{\mathbf{Y}}_c
=
F_{\mathrm{dec}}^{c}(\mathbf{r},\mathbf{X}_c)$,
preserving the native spatial resolution of city $c$.
The city-specific forecasting loss is defined as
$\mathcal{L}_c
=
\mathcal{L}_{1}(\hat{\mathbf{Y}}_c,\mathbf{Y}_c)
+
\lambda_{\mathrm{mse}}
\operatorname{MSE}(\hat{\mathbf{Y}}_c,\mathbf{Y}_c)
+
\lambda_{\mathrm{sp}}
\mathcal{L}_{\mathrm{sp}}(\hat{\mathbf{Y}}_c,\mathbf{Y}_c)$,
where $\mathcal{L}_{\mathrm{sp}}$ penalizes discrepancies in
spatial gradients between predicted and ground-truth maps,
and $\lambda_{\mathrm{mse}}$ and $\lambda_{\mathrm{sp}}$
control the corresponding loss contributions.

\subsection{Nash-Balanced Multi-City Optimization}
\label{sec:nash_optimization}

Joint multi-city training exposes the shared modules to city-specific
objectives arising from heterogeneous data distributions and spatial-temporal
patterns.
These objectives may induce conflicting gradients over the shared parameters,
making effective balancing important for stable multi-city optimization
~\cite{yu2020pcgrad,navon2022nashmtl}.
We therefore formulate the optimization of shared parameters as a Nash
bargaining problem and determine city weights from the joint geometry of their
gradients.


Let $\mathcal{L}_c$ denote the forecasting loss for city $c$, and let
$\Theta_s$ denote the trainable parameters shared across cities.
We denote the gradient of $\mathcal{L}_c$ with respect to $\Theta_s$ by
$\mathbf{g}_c$, stack the city-wise gradients as columns of $\mathbf{G}$,
and denote their Gram matrix by $\boldsymbol{\Gamma}$:
\begin{equation}
\mathbf{g}_c
=
\nabla_{\Theta_s}\mathcal{L}_c,
\qquad
\mathbf{G}
=
[\mathbf{g}_c]_{c\in\mathcal{C}},
\qquad
\boldsymbol{\Gamma}
=
\mathbf{G}^{\top}\mathbf{G}.
\label{eq:nash_gram}
\end{equation}
The Gram matrix $\boldsymbol{\Gamma}$ captures the pairwise geometry of
city-wise gradients in the shared parameter space.
We seek a common gradient direction $\mathbf{d}$ to balance the city-specific
objectives over the shared parameters, which are updated as
$\Theta_s \leftarrow \Theta_s-\eta\mathbf{d}$, where $\eta>0$ is the learning
rate.
We determine the common direction using a Nash bargaining objective
~\cite{navon2022nashmtl}.
Let
$\mathcal{B}_{\epsilon}
=
\{\mathbf{d}:\|\mathbf{d}\|_2\le\epsilon\}$
denote the feasible set with $\epsilon>0$.
The balanced direction is obtained by
\begin{equation}
\mathbf{d}^{*}
=
\arg\max_{\mathbf{d}\in\mathcal{B}_{\epsilon}}
\sum_{c\in\mathcal{C}}
\log\left(\mathbf{g}_c^{\top}\mathbf{d}\right),
\qquad
\mathbf{g}_c^{\top}\mathbf{d}>0.
\label{eq:nash_objective}
\end{equation}
This objective balances the competing city-wise gradients while maintaining
a positive improvement direction for each city.
The resulting direction can be expressed as a weighted combination of the
city-wise gradients,
$\mathbf{d}^{*}\propto\mathbf{G}\boldsymbol{\alpha}$,
where
$\boldsymbol{\alpha}\in\mathbb{R}_{+}^{|\mathcal{C}|}$
denotes the positive city-weight vector.
These weights are determined by the gradient geometry encoded in
$\boldsymbol{\Gamma}$.
Let $\boldsymbol{\alpha}^{-1}$ denote the element-wise reciprocal of
$\boldsymbol{\alpha}$.
The city weights satisfy 
$\boldsymbol{\Gamma}\boldsymbol{\alpha}
=
\boldsymbol{\alpha}^{-1}$.
The complete derivation is provided in
Appendix~\ref{app:nash_derivation}.

%

Since the Nash solution determines the common descent direction up to a
positive scale, we use $\mathbf{G}\boldsymbol{\alpha}$ as its representative
for optimizing the shared parameters.
Let $\mathbf{g}_{s}^{\mathrm{Nash}}$ denote this Nash-balanced shared gradient,
and let $\operatorname{sg}(\cdot)$ denote the stop-gradient operation, which
treats the Nash weights as constants during parameter optimization.
We define
\begin{equation}
\mathbf{g}_{s}^{\mathrm{Nash}}
=
\mathbf{G}\boldsymbol{\alpha}
=
\sum_{c\in\mathcal{C}}
\operatorname{sg}(\alpha_c)\mathbf{g}_c.
\label{eq:nash_update}
\end{equation}
Thus, $\alpha_c$ controls the contribution of city $c$ to the shared-parameter
update, while city-specific parameters are optimized using only their
corresponding loss $\mathcal{L}_c$ without Nash weighting.
The complete training procedure and implementation details are provided in
Appendix~\ref{experiment_setup}.

\section{Experiment}

We conduct extensive experiments to evaluate the multi-city urban dynamics prediction
capability and spatial-temporal knowledge grounding effectiveness of UrbanBind.
Specifically, we seek to answer the following research questions:
(1) Can UrbanBind effectively perform urban dynamics forecasting across
different cities?
(2) Does QA-Guided Spatial-Temporal Knowledge Grounding improve the VLM's
understanding of urban dynamics and produce more prediction-relevant
representations?
(3) How do the individual components of UrbanBind contribute to its overall
forecasting performance?
(4) How do different hyperparameter settings affect the predictive accuracy
and robustness of UrbanBind?

\begin{table*}[t]
\centering
\small
\setlength{\tabcolsep}{8pt}
\renewcommand{\arraystretch}{1.15}
\caption{Unified multi-city urban dynamics forecasting results on three cities.}
\vspace{-2mm}
\label{tab:unified_three_city}
\begin{tabular}{lcccccc}
\toprule
\multirow{2}{*}{Method}
& \multicolumn{2}{c}{NYCTAXI}
& \multicolumn{2}{c}{BIKECHI}
& \multicolumn{2}{c}{NYC-BIKE} \\
\cmidrule(lr){2-3}
\cmidrule(lr){4-5}
\cmidrule(lr){6-7}
& MAE & RMSE
& MAE & RMSE
& MAE & RMSE \\
\midrule

UniST
& 0.180 & 2.031
& 0.679 & 2.832
& 2.684 & 5.863 \\

UrbanGPT
& 0.176 & 1.930
& 0.725 & 3.352
& 3.386 & 8.064 \\

UrbanDiT
& 0.234 & 2.027
& 0.952 & 3.376
& 3.448 & 6.804 \\

UniFlow
& 0.432 & 2.799
& 1.253 & 4.441
& 3.529 & 7.115 \\

RegionTrans
& 2.405 & 4.198
& 3.291 & 6.546
& 4.441 & 9.220 \\

CrossTReS
& 2.246 & 3.762
& 2.609 & 4.483
& 4.212 & 7.077 \\

STBaT
& 0.552 & 2.440
& 1.582 & 5.048
& 4.990 & 10.646 \\

PLM-CUP
& 1.471 & 4.420
& 2.327 & 5.371
& 4.378 & 7.141 \\

\midrule

QA-Grounded VLM
& 0.401 & 3.233
& 1.243 & 4.859
& 4.132 & 8.973 \\

\textbf{UrbanBind}
& \textbf{0.169} & \textbf{1.892}
& \textbf{0.649} & \textbf{2.725}
& \textbf{2.540} & \textbf{5.538} \\

\bottomrule
\end{tabular}
\vspace{-2mm}
\end{table*}

\subsection{Datasets and Experimental Setup}
We evaluate UrbanBind on four hourly urban dynamics datasets from the LibCity
benchmark~\cite{10.1145/3474717.3483923}: NYCTAXI, NYC-BIKE, BIKECHI, and
BIKEDC, each containing inflow and outflow on its native spatial grid.
NYCTAXI, NYC-BIKE, and BIKECHI are used for joint multi-city training, while
BIKEDC is held out for evaluating cross-city generalization.
We use eight historical observations to predict the subsequent four steps and
instantiate the VLM with Qwen2.5-VL-3B-Instruct~\cite{bai2025qwen25vl}.
Forecasting performance is evaluated using mean absolute error (MAE) and root
mean squared error (RMSE), averaged over the four prediction horizons and two
dynamics channels.
Detailed evaluation metrics, dataset statistics, and experimental settings are
provided in Appendix~\ref{app:evaluation_metrics},
Appendix~\ref{dataset_details}, and Appendix~\ref{experiment_setup},
respectively.

\subsection{Baselines}
\label{sec:baselines}




We compare UrbanBind with eight representative baselines from two categories:
\emph{general-purpose and foundation urban models}, including
\textbf{UniST}~\cite{yuan2024unist},
\textbf{UrbanGPT}~\cite{li2024urbangpt},
\textbf{UrbanDiT}~\cite{yuan2025urbandit}, and
\textbf{UniFlow}~\cite{yuan2026uniflow};
and \emph{cross-city and language-augmented urban dynamics models}, including
\textbf{RegionTrans}~\cite{wang2019regiontrans},
\textbf{CrossTReS}~\cite{jin2022crosstres},
\textbf{STBaT}~\cite{hao2025stbat}, and
\textbf{PLM-CUP}~\cite{zhou2026plmcup}.
Implementation details are provided in Appendix~\ref{baseline_details}.

\begin{figure*}[ht]
    \centering
    \includegraphics[width=0.95\linewidth]{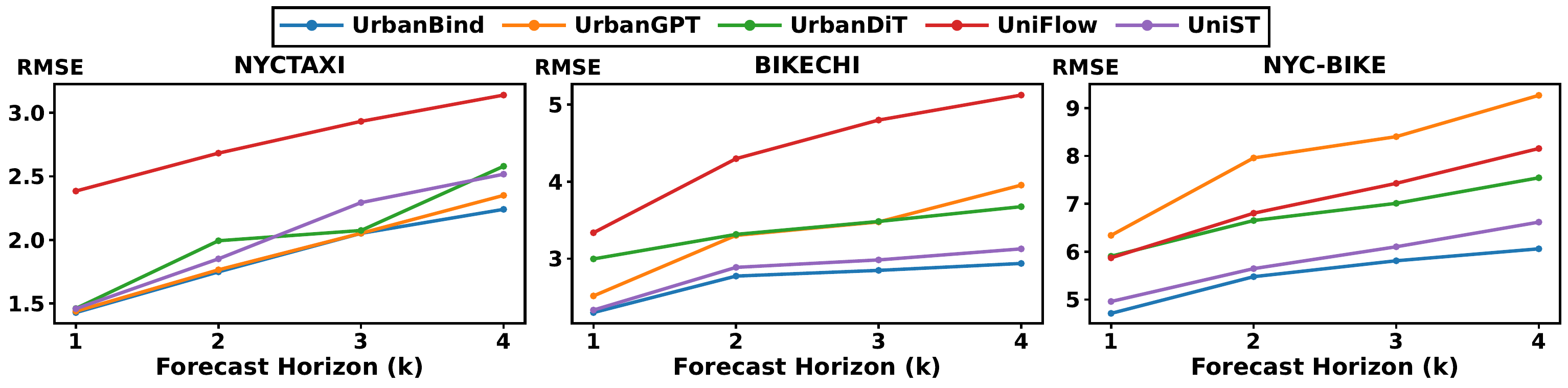}
    \vspace{-2mm}
    \caption{RMSE over forecast horizons(k) on NYCTAXI, BIKECHI, and NYC-BIKE.}
    \label{fig:main}
    \vspace{-2mm}
\end{figure*}

\begin{table*}[t]
\centering
\footnotesize
\setlength{\tabcolsep}{6pt}
\renewcommand{\arraystretch}{1.05}
\caption{Analysis of spatial-temporal knowledge grounding and representation quality.}
\label{tab:stage1_grounding}
\vspace{-2mm}
\begin{tabular}{llccccc}
\hline
Evidence & Setting
& CE $\downarrow$
& PPL $\downarrow$
& MAE $\downarrow$
& RMSE $\downarrow$
& $R^2 \uparrow$ \\
\hline

QA Grounding
& Base VLM
& 0.869
& 2.384
& --
& --
& -- \\

QA Grounding
& QA-Grounded VLM
& \textbf{0.126}
& \textbf{1.134}
& --
& --
& -- \\

\hline

Visual Grounding
& Correct Images
& --
& --
& \textbf{2.238}
& \textbf{6.491}
& -- \\

Visual Grounding
& Shuffled Time
& --
& --
& 3.612
& 9.214
& -- \\

Visual Grounding
& Permuted Cities
& --
& --
& 2.391
& 7.115
& -- \\

Visual Grounding
& Blank Images
& --
& --
& 3.370
& 8.538
& -- \\

\hline

QA Representation Probe
& Base VLM
& --
& --
& 0.158
& 0.252
& 0.112 \\

QA Representation Probe
& QA-Grounded VLM
& --
& --
& \textbf{0.098}
& \textbf{0.163}
& \textbf{0.626} \\

\hline
\end{tabular}

\vspace{1mm}
\begin{minipage}{0.98\textwidth}
\footnotesize
\textit{\textbf{Notes.}}
\textbf{QA Grounding} compares the base and QA-grounded VLMs on the QA test set
using assistant-token CE and PPL.
For \textbf{Visual Grounding}, \textbf{Correct Images} uses the original P8
inputs; \textbf{Shuffled Time} permutes the eight historical observations
within each city; \textbf{Permuted Cities} swaps visual inputs across cities;
and \textbf{Blank Images} removes the visual dynamics content.
For the \textbf{QA Representation Probe}, ridge regression is applied to
frozen base and QA-grounded representations to predict the normalized future target.
\end{minipage}
\vspace{-2mm}
\end{table*}

\noindent\textbf{Results of Question (1) (Multi-City Forecasting Performance).}
To evaluate whether UrbanBind can consistently achieve strong forecasting
performance under unified multi-city modeling, we report the overall results
on the three training cities in Tab.~\ref{tab:unified_three_city}.
We further visualize the horizon-wise RMSE in Fig.~\ref{fig:main} to examine
prediction performance as the forecasting horizon increases.
Tab.~\ref{tab:unified_three_city} shows that UrbanBind achieves the best
overall performance across NYCTAXI, BIKECHI, and NYC-BIKE, obtaining the
lowest MAE and RMSE on all three datasets.
Fig.~\ref{fig:main} further shows that UrbanBind maintains consistently low
forecasting errors across different horizons, with particularly clear
advantages on BIKECHI and NYC-BIKE as the prediction horizon increases.
These results demonstrate that UrbanBind can effectively model heterogeneous
urban dynamics within a unified multi-city forecasting framework.

\noindent\textbf{Results of Question (2) (Spatial-Temporal Knowledge Grounding).}
Tab.~\ref{tab:stage1_grounding} evaluates the QA-grounded VLM from three
complementary perspectives.
Compared with the base VLM, QA grounding substantially reduces cross-entropy
and perplexity on the QA test set, demonstrating improved understanding of
urban dynamics.
Performance also consistently degrades when the temporal order is shuffled,
city inputs are permuted, or visual dynamics are removed, confirming that the
grounded VLM effectively uses the historical visual and temporal context rather
than relying solely on textual instructions.
Finally, linear probing yields substantially lower forecasting errors and
higher $R^2$, indicating that QA grounding produces more prediction-relevant
representations.
Together, these results show that QA-Guided Spatial-Temporal Knowledge
Grounding improves urban dynamics understanding and representation quality.
Further analysis of representation evolution and VLM--dynamics integration is
provided in Appendix~\ref{app:representation_analysis}.








\begin{figure*}[t]
\centering

\begin{minipage}[t]{0.58\textwidth}
\vspace{0pt}
\centering

\captionof{table}{
Ablation study of UrbanBind on three urban dynamics datasets.
}
\label{tab:ablation_urbanbind}
\vspace{-2mm}

\scriptsize
\setlength{\tabcolsep}{2.8pt}
\renewcommand{\arraystretch}{1.03}

\begin{tabular}{llcccccc}
\toprule
\multirow{2}{*}{Dataset}
& \multirow{2}{*}{Metric}
& \multirow{2}{*}{Full}
& \multirow{2}{*}{w/o QG}
& \multicolumn{2}{c}{UDE}
& \multirow{2}{*}{w/o MP}
& \multirow{2}{*}{w/o NBO} \\
\cmidrule(lr){5-6}
&
&
&
&
w/o STE
& w/o CCI
&
& \\
\midrule

\multirow{2}{*}{NYCTAXI}
& MAE
& \textbf{0.169}
& 0.180
& 0.198
& 0.194
& 0.184
& 0.183 \\
& RMSE
& \textbf{1.892}
& 1.921
& 2.270
& 2.111
& 2.054
& 1.955 \\
\midrule

\multirow{2}{*}{BIKECHI}
& MAE
& \textbf{0.649}
& 0.658
& 0.751
& 0.686
& 0.734
& 0.687 \\
& RMSE
& \textbf{2.725}
& 2.807
& 3.195
& 2.912
& 3.022
& 2.808 \\
\midrule

\multirow{2}{*}{NYC-BIKE}
& MAE
& \textbf{2.540}
& 2.684
& 3.071
& 2.939
& 2.883
& 2.867 \\
& RMSE
& \textbf{5.538}
& 5.581
& 6.910
& 6.231
& 6.250
& 6.150 \\
\bottomrule
\end{tabular}

\vspace{0.8mm}

\begin{minipage}{0.98\linewidth}
\tiny
\textit{\textbf{Notes.}}
\textbf{QG:} QA-Guided Spatial-Temporal Knowledge Grounding;
\textbf{UDE:} Multi-City Urban Dynamics Encoding;
\textbf{STE:} Spatial-Temporal Encoding;
\textbf{CCI:} Cross-City Interaction;
\textbf{MP:} VLM-Conditioned Multi-Projector;
\textbf{NBO:} Nash-Balanced Multi-City Optimization.
\end{minipage}

\end{minipage}
\hfill
\begin{minipage}[t]{0.40\textwidth}
\vspace{0pt}
\centering

\includegraphics[
    width=\linewidth
]{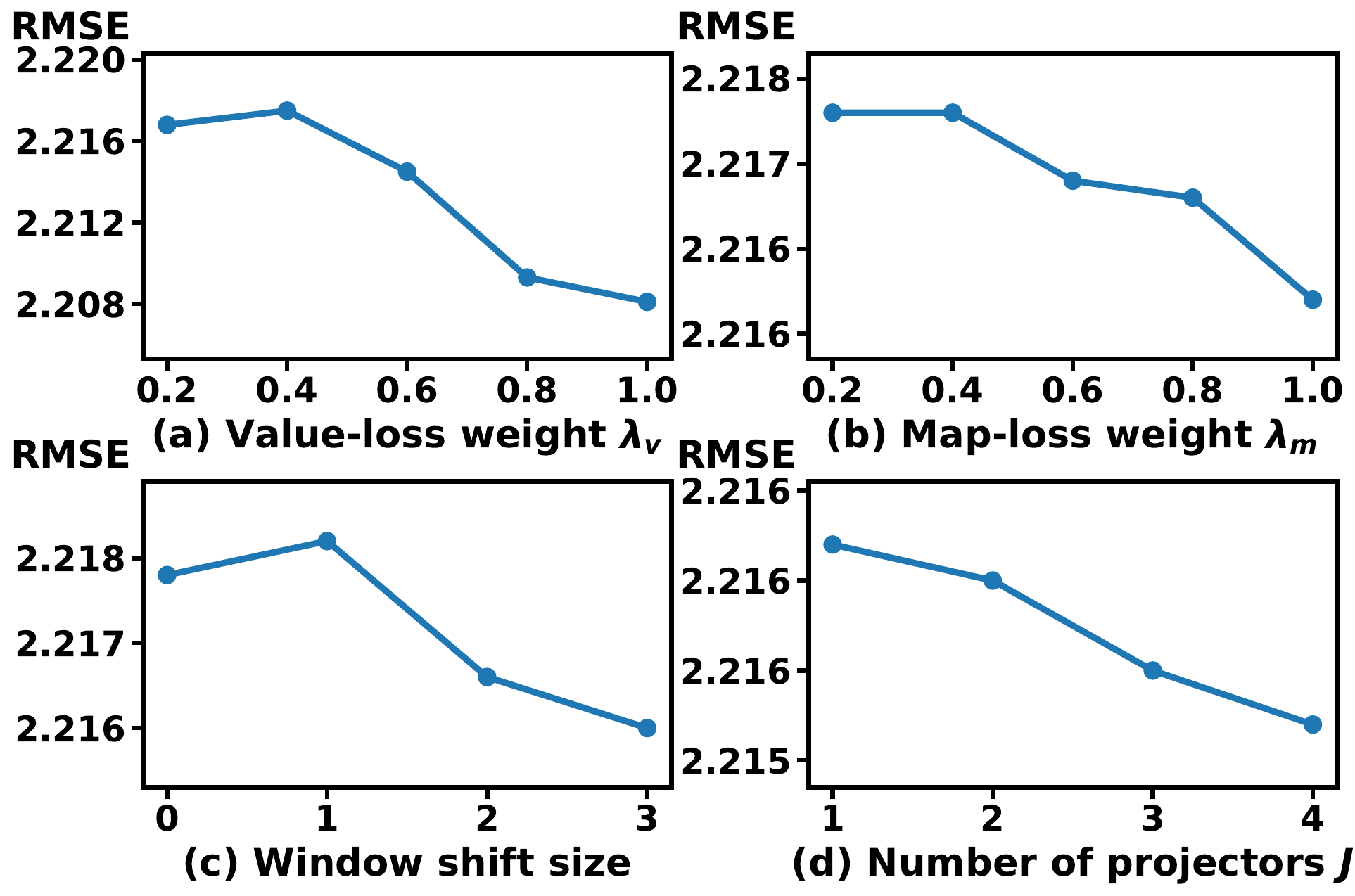}

\vspace{-2mm}

\captionof{figure}{
Hyperparameter sensitivity on NYCTAXI using final forecasting RMSE.
}
\label{fig:hyper_sensitivity}

\end{minipage}

\vspace{-2mm}
\end{figure*}

\noindent\textbf{Results of Question (3) (Ablation Studies).}
Tab.~\ref{tab:ablation_urbanbind} shows that removing any major component
consistently degrades forecasting performance across all three datasets.
Removing QA-Guided Spatial-Temporal Knowledge Grounding confirms the benefit of
adapting the VLM to urban dynamics and forecasting tasks, while ablating
Multi-City Urban Dynamics Encoding---especially spatial-temporal encoding---causes
the largest performance drop, highlighting the importance of explicit numerical
dynamics modeling and cross-city interaction.
Removing the VLM-conditioned multi-projector also worsens performance,
demonstrating the benefit of projecting numerical dynamics before fusion with
the QA-grounded VLM representation.
Finally, removing Nash-Balanced Multi-City Optimization consistently increases
forecasting error, confirming its contribution to balancing heterogeneous
city-wise objectives during joint training.



\noindent\textbf{Results of Question (4) (Hyperparameter Sensitivity Analysis).}
Fig.~\ref{fig:hyper_sensitivity} evaluates the sensitivity of UrbanBind to the
Stage~1 loss weights $\lambda_v$ and $\lambda_m$, Stage~2 window shift size,
and number of projectors $J$ using final RMSE on NYCTAXI.
Increasing $\lambda_v$ generally improves performance, while varying
$\lambda_m$ or the window shift size produces only minor changes.
Increasing $J$ also gradually reduces RMSE, suggesting that additional
projectors provide greater capacity for VLM--dynamics integration.
Overall, UrbanBind remains stable across the tested hyperparameter ranges,
indicating limited sensitivity to these configurations.
\section{Related Work}

\noindent\textbf{Unified and Cross-City Urban Dynamics Prediction.}
Recent studies increasingly pursue unified spatial-temporal modeling across
heterogeneous cities, data structures, and prediction tasks.
UniST~\cite{yuan2024unist} learns transferable urban representations through
large-scale pretraining and prompting, while
OpenCity~\cite{li2025opencity}, UniFlow~\cite{yuan2026uniflow}, and
UrbanDiT~\cite{yuan2025urbandit} extend unified modeling across cities,
spatial structures, and urban tasks.
TransFM~\cite{jiang2026transfm} and SQGEF~\cite{wang2025sqgef} further address
cross-city heterogeneity and spatial-granularity differences.
Cross-city transfer methods such as
CrossTReS~\cite{jin2022crosstres} and STBaT~\cite{hao2025stbat} improve
knowledge transfer through selective source-region weighting and balanced
transfer learning.
Unlike these approaches, UrbanBind preserves city-specific native-grid
dynamics while enabling explicit cross-city interaction and VLM--dynamics
integration.

\noindent\textbf{Language- and Vision-Augmented Spatial-Temporal Forecasting.}
Language and vision models have also been introduced to enhance numerical
forecasting.
UrbanGPT~\cite{li2024urbangpt} combines a spatial-temporal encoder with an
instruction-tuned LLM, while FSTLLM~\cite{jiang2025fstllm} and
PLM-CUP~\cite{zhou2026plmcup} leverage pretrained language-model knowledge for
few-shot or cross-city prediction.
Time-VLM~\cite{zhong2025timevlm} jointly models temporal, visual, and textual
representations, and ST-Vision-LLM~\cite{yang2025stvisionllm} treats traffic
matrices as structured visual inputs.
UrbanBind differs by grounding task-aware spatial-temporal knowledge through
structured QA supervision and explicitly integrating the resulting VLM
representations with heterogeneous multi-city numerical dynamics.
\section{Conclusion}

In this work, we introduced \textbf{UrbanBind}, a unified visual-language
framework for multi-city urban dynamics prediction.
UrbanBind first employs QA-Guided Spatial-Temporal Knowledge Grounding to
adapt a pretrained VLM to quantitative spatial-temporal patterns and flexible
prediction tasks.
It then combines the QA-grounded VLM with Multi-City Urban Dynamics Encoding,
which preserves city-specific native grids while enabling cross-city
information exchange and explicit numerical dynamics modeling.
Nash-Balanced Multi-City Optimization further mitigates conflicting city-wise
updates during joint training while preserving city-specific optimization.
Extensive experiments on heterogeneous real-world urban dynamics datasets show
that UrbanBind consistently achieves strong unified forecasting performance.
Further grounding analyses demonstrate improved spatial-temporal knowledge and
representation quality in the QA-grounded VLM, while ablation studies confirm
the contributions of the grounding, multi-city dynamics encoding,
VLM-conditioned projection, and Nash-balanced optimization.
Overall, UrbanBind provides a unified framework for integrating task-aware VLM
representations with explicit numerical dynamics modeling across heterogeneous
cities.
\subsection*{AI use statement}
Generative AI tools were used to assist with language polishing,
literature retrieval and discovery, the design of supplementary
experiments in the appendix, the refinement and debugging of
research code, and figure layout and formatting adjustments.
All AI-assisted experimental designs, retrieved references,
code modifications, and manuscript revisions were manually
reviewed and verified by the authors.
The authors take full responsibility for the experimental
methodology, reported results, final manuscript, and
implementation of this work.

\subsection*{Reproducibility statement}
We provide detailed information for reproducing UrbanBind in
Appendix~\ref{REPRODUCIBILITY}, including the dataset descriptions and public
data sources, evaluation metrics, experimental settings, QA construction,
optimization details, and baseline implementations.
We also release an implementation of UrbanBind at
\url{https://github.com/Yliu1111/UrbanBind.git}.

\bibliography{iclr2027_conference}

@inproceedings{wang2025sqgef,
  title={Unifying Knowledge from Diverse Datasets to Enhance Spatial-Temporal Modeling: A Granularity-Adaptive Geographical Embedding Approach.},
  author={Wang, Zhigaoyuan and Sun, Ying and Zhu, Hengshu},
  booktitle={ICML},
  year={2025}
}

@inproceedings{chen2025climateiqa,
  title={ClimateIQA: A new dataset and benchmark to advance vision-language models in meteorology anomalies analysis},
  author={Chen, Jian and Zhou, Peilin and Hua, Yining and Chong, Dading and Cao, Meng and Li, Yaowei and Chen, Wei and Zhu, Bing and Liang, Junwei and Yuan, Zixuan},
  booktitle={Proceedings of the 31st ACM SIGKDD Conference on Knowledge Discovery and Data Mining V. 2},
  pages={5322--5333},
  year={2025}
}

@article{yang2025stvisionllm,
  title={Vision-llms for spatiotemporal traffic forecasting},
  author={Yang, Ning and Zhong, Hengyu and Zhang, Haijun and Berry, Randall},
  journal={arXiv preprint arXiv:2510.11282},
  year={2025}
}

@inproceedings{navon2022nashmtl,
  title={Multi-task learning as a bargaining game},
  author={Navon, Aviv and Shamsian, Aviv and Achituve, Idan and Maron, Haggai and Kawaguchi, Kenji and Chechik, Gal and Fetaya, Ethan},
  journal={arXiv preprint arXiv:2202.01017},
  year={2022}
}

@article{yuan2026uniflow,
  title={UniFlow: a foundation model for unified urban spatio-temporal flow prediction},
  author={Yuan, Yuan and Ding, Jingtao and Han, Chonghua and Sheng, Zhi and Jin, Depeng and Li, Yong},
  journal={IEEE Transactions on Mobile Computing},
  year={2026},
  publisher={IEEE}
}

@inproceedings{yuan2025urbandit,
  title={Diffusion transformers as open-world spatiotemporal foundation models},
  author={Yuan, Yuan and Han, Chonghua and Ding, Jingtao and Zhang, Guozhen and Jin, Depeng and Li, Yong},
  journal={Advances in Neural Information Processing Systems},
  volume={38},
  pages={30518--30545},
  year={2026}
}

@article{li2025opencity,
  title={Open spatio-temporal foundation models for traffic prediction},
  author={Li, Zhonghang and Xia, Long and Shi, Lei and Xu, Yong and Yin, Dawei and Huang, Chao},
  journal={ACM Transactions on Intelligent Systems and Technology},
  year={2025},
  publisher={ACM New York, NY}
}

@article{jiang2026transfm,
  title={TransFM: A foundation model for cross-city multimodal transportation demand prediction},
  author={Jiang, Zhihuan and Huang, Ailing and Jiang, Renhe and Qi, Geqi and Luo, Qian and Sekimoto, Yoshihide},
  journal={Transportation Research Part C: Emerging Technologies},
  volume={186},
  pages={105618},
  year={2026},
  publisher={Elsevier}
}

@inproceedings{zhong2025timevlm,
  title={Time-vlm: Exploring multimodal vision-language models for augmented time series forecasting},
  author={Zhong, Siru and Liang, Yuxuan and Ruan, Weilin and Jin, Ming and Li, Huan and Wen, Qingsong},
  booktitle={AI for Time Series},
  pages={173--203},
  year={2025},
  publisher={CRC Press}
}

@inproceedings{jiang2025fstllm,
  title={FSTLLM: Spatio-temporal LLM for few shot time series forecasting},
  author={Jiang, Yue and Chen, Yile and Li, Xiucheng and Chao, Qin and Liu, Shuai and Cong, Gao},
  booktitle={Forty-second International Conference on Machine Learning},
  year={2025}
}

@article{xie2020urbanflow,
  title={Urban flow prediction from spatiotemporal data using machine learning: A survey},
  author={Xie, Peng and Li, Tianrui and Liu, Jia and Du, Shengdong and Yang, Xin and Zhang, Junbo},
  journal={Information Fusion},
  volume={59},
  pages={1--12},
  year={2020},
  publisher={Elsevier}
}

@article{li2024dualtrack,
  title={Dual-track spatio-temporal learning for urban flow prediction with adaptive normalization},
  author={Li, Xiaoyu and Gong, Yongshun and Liu, Wei and Yin, Yilong and Zheng, Yu and Nie, Liqiang},
  journal={Artificial Intelligence},
  volume={328},
  pages={104065},
  year={2024},
  publisher={Elsevier}
}

@inproceedings{zhao2026stvlm,
  title={ST-VLM: A Spatial-to-Image Multimodal Spatial-Temporal Prediction Framework with Vision-Language Model},
  author={Zhao, Tong and Du, Junping and Xue, Zhe and Liang, Meiyu and Li, Aijing and Meng, Xiaolong and Liu, Dandan},
  booktitle={Proceedings of the AAAI Conference on Artificial Intelligence},
  volume={40},
  number={19},
  pages={16441--16449},
  year={2026}
}

@inproceedings{yuan2024unist,
  title={Unist: A prompt-empowered universal model for urban spatio-temporal prediction},
  author={Yuan, Yuan and Ding, Jingtao and Feng, Jie and Jin, Depeng and Li, Yong},
  booktitle={Proceedings of the 30th ACM SIGKDD conference on knowledge discovery and data mining},
  pages={4095--4106},
  year={2024}
}

@inproceedings{li2024urbangpt,
  title={Urbangpt: Spatio-temporal large language models},
  author={Li, Zhonghang and Xia, Lianghao and Tang, Jiabin and Xu, Yong and Shi, Lei and Xia, Long and Yin, Dawei and Huang, Chao},
  booktitle={Proceedings of the 30th ACM SIGKDD conference on knowledge discovery and data mining},
  pages={5351--5362},
  year={2024}
}

@inproceedings{wang2019regiontrans,
  title={Cross-city transfer learning for deep spatio-temporal prediction},
  author={Wang, Leye and Geng, Xu and Ma, Xiaojuan and Liu, Feng and Yang, Qiang},
  journal={arXiv preprint arXiv:1802.00386},
  year={2018}
}

@inproceedings{jin2022crosstres,
  title={Selective cross-city transfer learning for traffic prediction via source city region re-weighting},
  author={Jin, Yilun and Chen, Kai and Yang, Qiang},
  booktitle={Proceedings of the 28th ACM SIGKDD conference on knowledge discovery and data mining},
  pages={731--741},
  year={2022}
}

@inproceedings{hao2025stbat,
  title={Balancing Imbalance: Data-Scarce Urban Flow Prediction via Spatio-Temporal Balanced Transfer Learning.},
  author={Hao, Xinyan and Wan, Huaiyu and Guo, Shengnan and Lin, Youfang},
  booktitle={IJCAI},
  pages={2865--2873},
  year={2025}
}

@inproceedings{zhou2026plmcup,
  title={Exploiting pre-trained language model for cross-city urban flow prediction guided by information-theoretic analysis},
  author={Zhou, Qiang and Tong, Xudong and Liu, Yuting and Liu, Chuanxing and Gu, Jingjing},
  booktitle={Proceedings of the AAAI Conference on Artificial Intelligence},
  volume={40},
  number={19},
  pages={16513--16521},
  year={2026}
}

@article{huang2024urbanclip,
  title={Zero-shot urban function inference with street view images through prompting a pretrained vision-language model},
  author={Huang, Weiming and Wang, Jing and Cong, Gao},
  journal={International Journal of Geographical Information Science},
  volume={38},
  number={7},
  pages={1414--1442},
  year={2024},
  publisher={Taylor \& Francis}
}

@inproceedings{radford2021clip,
  title={Learning transferable visual models from natural language supervision},
  author={Radford, Alec and Kim, Jong Wook and Hallacy, Chris and Ramesh, Aditya and Goh, Gabriel and Agarwal, Sandhini and Sastry, Girish and Askell, Amanda and Mishkin, Pamela and Clark, Jack and others},
  booktitle={International conference on machine learning},
  pages={8748--8763},
  year={2021},
  organization={PmLR}
}

@inproceedings{sima2024drivelm,
  title={Drivelm: Driving with graph visual question answering},
  author={Sima, Chonghao and Renz, Katrin and Chitta, Kashyap and Chen, Li and Zhang, Hanxue and Xie, Chengen and Bei{\ss}wenger, Jens and Luo, Ping and Geiger, Andreas and Li, Hongyang},
  booktitle={European conference on computer vision},
  pages={256--274},
  year={2024},
  organization={Springer}
}

@inproceedings{xu2025drivegpt4v2,
  title={Drivegpt4-v2: Harnessing large language model capabilities for enhanced closed-loop autonomous driving},
  author={Xu, Zhenhua and Bai, Yan and Zhang, Yujia and Li, Zhuoling and Xia, Fei and Wong, Kwan-Yee K and Wang, Jianqiang and Zhao, Hengshuang},
  booktitle={2025 IEEE/CVF Conference on Computer Vision and Pattern Recognition (CVPR)},
  pages={17261--17270},
  year={2025},
  organization={IEEE}
}

@inproceedings{zhang2025tsjt,
  title={Drawing informative gradients from sources: A one-stage transfer learning framework for cross-city spatiotemporal forecasting},
  author={Zhang, Yudong and Wang, Xu and Yu, Xuan and Sun, Zhaoyang and Wang, Kai and Wang, Yang},
  booktitle={Proceedings of the AAAI Conference on Artificial Intelligence},
  volume={39},
  number={1},
  pages={1147--1155},
  year={2025}
}

@inproceedings{liu2023llava,
  title={Visual instruction tuning},
  author={Liu, Haotian and Li, Chunyuan and Wu, Qingyang and Lee, Yong Jae},
  journal={Advances in neural information processing systems},
  volume={36},
  pages={34892--34916},
  year={2023}
}

@inproceedings{jin2024timellm,
  title={Time-llm: Time series forecasting by reprogramming large language models},
  author={Jin, Ming and Wang, Shiyu and Ma, Lintao and Chu, Zhixuan and Zhang, James and Shi, Xiaoming and Chen, Pin-Yu and Liang, Yuxuan and Li, Yuan-Fang and Pan, Shirui and others},
  booktitle={International conference on learning representations},
  volume={2024},
  pages={23857--23880},
  year={2024}
}

@inproceedings{zhang2017stresnet,
  title={Deep spatio-temporal residual networks for citywide crowd flows prediction},
  author={Zhang, Junbo and Zheng, Yu and Qi, Dekang},
  booktitle={Proceedings of the AAAI conference on artificial intelligence},
  volume={31},
  number={1},
  year={2017}
}

@inproceedings{dai2023instructblip,
  title={Instructblip: Towards general-purpose vision-language models with instruction tuning},
  author={Dai, Wenliang and Li, Junnan and Li, Dongxu and Tiong, Anthony and Zhao, Junqi and Wang, Weisheng and Li, Boyang and Fung, Pascale N and Hoi, Steven},
  journal={Advances in neural information processing systems},
  volume={36},
  pages={49250--49267},
  year={2023}
}

@inproceedings{yu2020pcgrad,
  title={Gradient surgery for multi-task learning},
  author={Yu, Tianhe and Kumar, Saurabh and Gupta, Abhishek and Levine, Sergey and Hausman, Karol and Finn, Chelsea},
  journal={Advances in neural information processing systems},
  volume={33},
  pages={5824--5836},
  year={2020}
}

@article{bai2025qwen25vl,
  title={Qwen2.5-VL Technical Report}, 
      author={Shuai Bai and Keqin Chen and Xuejing Liu and Jialin Wang and Wenbin Ge and Sibo Song and Kai Dang and Peng Wang and Shijie Wang and Jun Tang and Humen Zhong and Yuanzhi Zhu and Mingkun Yang and Zhaohai Li and Jianqiang Wan and Pengfei Wang and Wei Ding and Zheren Fu and Yiheng Xu and Jiabo Ye and Xi Zhang and Tianbao Xie and Zesen Cheng and Hang Zhang and Zhibo Yang and Haiyang Xu and Junyang Lin},
      year={2025},
      eprint={2502.13923},
      archivePrefix={arXiv},
      primaryClass={cs.CV},
      url={https://arxiv.org/abs/2502.13923}, 
}

@inproceedings{liu2024itransformer,
  title={itransformer: Inverted transformers are effective for time series forecasting},
  author={Liu, Yong and Hu, Tengge and Zhang, Haoran and Wu, Haixu and Wang, Shiyu and Ma, Lintao and Long, Mingsheng},
  booktitle={International conference on learning representations},
  volume={2024},
  pages={11116--11140},
  year={2024}
}

@article{wang2024timexer,
  title={Timexer: Empowering transformers for time series forecasting with exogenous variables},
  author={Wang, Yuxuan and Wu, Haixu and Dong, Jiaxiang and Qin, Guo and Zhang, Haoran and Liu, Yong and Qiu, Yunzhong and Wang, Jianmin and Long, Mingsheng},
  journal={Advances in neural information processing systems},
  volume={37},
  pages={469--498},
  year={2024}
}

@inproceedings{liu2025timer,
  title={Timer-xl: Long-context transformers for unified time series forecasting},
  author={Liu, Yong and Qin, Guo and Huang, Xiangdong and Wang, Jianmin and Long, Mingsheng},
  booktitle={International Conference on Learning Representations},
  volume={2025},
  pages={83982--84006},
  year={2025}
}

@inproceedings{zhang2024personalized,
  title={Personalized Federated Learning for Cross-City Traffic Prediction.},
  author={Zhang, Yu and Lu, Hua and Liu, Ning and Xu, Yonghui and Li, Qingzhong and Cui, Lizhen},
  booktitle={IJCAI},
  pages={5526--5534},
  year={2024}
}

@inproceedings{10.1145/3474717.3483923,
  title={Libcity: An open library for traffic prediction},
  author={Wang, Jingyuan and Jiang, Jiawei and Jiang, Wenjun and Li, Chao and Zhao, Wayne Xin},
  booktitle={Proceedings of the 29th international conference on advances in geographic information systems},
  pages={145--148},
  year={2021}
}
\bibliographystyle{iclr2027_conference}

\appendix
\section{APPENDIX FOR REPRODUCIBILITY}
\label{REPRODUCIBILITY}
To support reproducibility, we release our code and provide detailed
dataset and preprocessing specifications.~\footnote{UrbanBind code: \url{https://github.com/Yliu1111/UrbanBind.git}}

\subsection{Detailed Description of the Dataset}\label{dataset_details}
We use four urban dynamics datasets from the LibCity benchmark~\cite{10.1145/3474717.3483923}, collected from three cities: taxi flow in New York City (NYCTAXI), bike flow in New York City (NYCBike), bike flow in Chicago (BIKECHI), and bike flow in Washington, D.C. (BIKEDC). NYCTAXI, NYCBike, and BIKECHI are used in the main experiments, while BIKEDC is held out for evaluating cross-city generalization.

\noindent\textbf{Data description.}
NYCTAXI spans January 1--March 31, 2014 (90 days), NYCBike spans April 1--September 30, 2014 (183 days), and BIKECHI/BIKEDC span July 1--September 30, 2020 (92 days). All datasets are organized as grid-based urban dynamics data at an hourly resolution, where inflow counts movements entering each grid cell and outflow counts movements leaving each grid cell. NYCTAXI uses a $10\times20$ spatial grid, NYCBike and BIKEDC use a $16\times8$ grid, and BIKECHI uses a $15\times18$ grid. Each observation contains two channels corresponding to inflow and outflow. Overall, NYCTAXI has shape $(2160,2,10,20)$, NYCBike has shape $(4392,2,16,8)$, BIKECHI has shape $(2208,2,15,18)$, and BIKEDC has shape $(2208,2,16,8)$.

\subsection{Evaluation Metrics}
\label{app:evaluation_metrics}

We use different evaluation metrics according to the corresponding experimental
objective.
For the main forecasting, cross-city transfer, ablation, and hyperparameter
experiments, we report mean absolute error (MAE) and root mean squared error
(RMSE).
For QA grounding, we additionally report cross-entropy (CE) and perplexity
(PPL), while representation probing is evaluated using MAE, RMSE, and the
coefficient of determination ($R^2$).
Centered kernel alignment (CKA) is further used to measure structural
correspondence between learned representations.

\noindent\textbf{MAE and RMSE.}
Given $N$ target values $\{y_i\}_{i=1}^{N}$ and predictions
$\{\hat{y}_i\}_{i=1}^{N}$, MAE and RMSE are defined as
\begin{equation}
\mathrm{MAE}
=
\frac{1}{N}
\sum_{i=1}^{N}
\left|y_i-\hat{y}_i\right|,
\end{equation}
and
\begin{equation}
\mathrm{RMSE}
=
\sqrt{
\frac{1}{N}
\sum_{i=1}^{N}
\left(y_i-\hat{y}_i\right)^2
}.
\end{equation}
Lower values indicate better predictive accuracy.
For urban dynamics forecasting, the reported scores are aggregated over the
four prediction horizons and the two dynamics channels, inflow and outflow.

\noindent\textbf{Cross-Entropy and Perplexity.}
For the QA grounding analysis, CE is computed only over the target answer
tokens:
\begin{equation}
\mathrm{CE}
=
-\frac{1}{N_{\mathrm{tok}}}
\sum_{q}
\sum_{t\in\mathcal{A}_q}
\log
p_{\psi}
\left(
a_{q,t}
\mid
\mathcal{I}_q,\phi_q,a_{q,<t}
\right),
\end{equation}
where $\mathcal{A}_q$ denotes the target answer-token positions and
$N_{\mathrm{tok}}$ is the total number of evaluated answer tokens.
Perplexity is derived from CE as
\begin{equation}
\mathrm{PPL}
=
\exp(\mathrm{CE}).
\end{equation}
Lower CE and PPL indicate higher likelihood assigned to the correct target
answers.

\noindent\textbf{Coefficient of Determination.}
For the representation probing experiments, $R^2$ measures how much of the
variation in the prediction target can be explained by a linear probe:
\begin{equation}
R^2
=
1-
\frac{
\sum_{i=1}^{N}(y_i-\hat{y}_i)^2
}{
\sum_{i=1}^{N}(y_i-\bar{y})^2
},
\end{equation}
where $\bar{y}$ denotes the mean target value.
Higher $R^2$ indicates that the learned representation makes more
prediction-relevant information accessible to the linear probe.

\noindent\textbf{Centered Kernel Alignment.}
We use linear CKA to quantify structural correspondence between two
representations.
Given centered representation matrices
$\mathbf{X}\in\mathbb{R}^{N\times d_x}$ and
$\mathbf{Y}\in\mathbb{R}^{N\times d_y}$, linear CKA is defined as
\begin{equation}
\mathrm{CKA}(\mathbf{X},\mathbf{Y})
=
\frac{
\left\|
\mathbf{X}^{\top}\mathbf{Y}
\right\|_F^2
}{
\left\|
\mathbf{X}^{\top}\mathbf{X}
\right\|_F
\left\|
\mathbf{Y}^{\top}\mathbf{Y}
\right\|_F
}.
\end{equation}
Higher CKA indicates stronger structural correspondence between the two
representation spaces.
In our analyses, CKA is used both to compare learned representations with
future urban dynamics targets and to examine correspondence between VLM and
numerical dynamics representations.

\subsection{Experimental Setup}
\label{experiment_setup}

We use eight historical observations to predict the subsequent four steps and
train UrbanBind across NYCTAXI, BIKECHI, and NYC-BIKE while preserving their
native grids.
Qwen2.5-VL-3B-Instruct~\cite{bai2025qwen25vl} is used as the base VLM.

\noindent\textbf{Training Procedure.}
UrbanBind is trained in two stages.
In Stage 1, \emph{QA-Guided Spatial-Temporal Knowledge Grounding}, we optimize
$\mathcal{L}_{\mathrm{ground}}$ to adapt the VLM to spatial-temporal urban
dynamics and flexible prediction tasks.
In Stage 2, \emph{Multi-City Urban Dynamics Encoding and Prediction}, the
QA-grounded VLM encoder $\mathcal{E}_{\mathrm{QA}}$ and VLM backbone
$\overline{\mathcal{T}}$ are frozen, while all remaining modules are trainable.
The shared parameters are optimized using the Nash-balanced gradient
$\mathbf{g}_{s}^{\mathrm{Nash}}$, while city-specific parameters are optimized
using their corresponding forecasting losses $\mathcal{L}_c$.

\noindent\textbf{Stage 1: QA-Guided Spatial-Temporal Knowledge Grounding.}
Stage~1 is trained on the QA data constructed from the three training cities,
with BIKEDC excluded.
The vision tower and base language-model parameters are frozen, while the
vision-language merger, language-side LoRA modules, and auxiliary value and
map prediction heads are optimized.
LoRA is applied to the language attention and MLP projections with rank
$r=16$, scaling factor $\alpha=32$, and dropout $0.05$.
We use AdamW with learning rates of $1.0\times10^{-4}$,
$2.0\times10^{-5}$, and $5.0\times10^{-4}$ for the LoRA parameters,
vision-language merger, and auxiliary heads, respectively, with weight decay
$0.01$ and a cosine schedule with $3\%$ warmup.
The value and map losses are weighted equally, i.e.,
$\lambda_v=\lambda_m=1$.
Training uses four GPUs with a micro-batch size of 1 and two-step gradient
accumulation, yielding an effective batch size of 8, for up to 5 epochs with
validation-based early stopping.
We use BF16 mixed precision, gradient clipping with maximum norm $1.0$, and
random seed 42.

\noindent\textbf{Stage 2: Multi-City Urban Dynamics Encoding and Prediction.}
The QA-grounded VLM encoder and backbone are frozen during Stage~2.
We use AdamW with learning rates of $1.5\times10^{-4}$,
$1.0\times10^{-4}$, and $7.5\times10^{-4}$ for the dynamics encoders,
projection and fusion modules, and forecasting heads, respectively, together
with a cosine schedule and $2\%$ warmup.
Training uses four GPUs with a micro-batch size of 1 and three-step gradient
accumulation, yielding an effective batch size of 12, for up to 50 epochs with
validation-based early stopping.

\subsection{Structured Urban-Dynamics QA Design}
\label{app:qa_design}

We construct a structured urban-dynamics QA corpus to ground the VLM in
quantitative spatial-temporal patterns of urban dynamics and cross-city
relationships before downstream forecasting.
The corpus contains 18 understanding-oriented QA families and 8
prediction-oriented families.
Rather than treating forecasting as a single end-to-end mapping, these tasks
decompose urban dynamics reasoning into temporal, spatial, joint
spatial-temporal, and cross-city capabilities.

\subsubsection{Spatial Granularity and Visual Input}
\label{app:visual_rendering}

Each QA example is constructed from the historical numerical dynamics tensor
$\mathbf{X}_c\in\mathbb{R}^{L\times M\times H_c\times W_c}$.
For each city and dynamics channel, the native
$H_c\times W_c$ grid at each historical step is rendered as a heatmap without
spatial resizing.
The visualization range is determined by the 1st and 99th percentiles computed
from the corresponding city's training split, while the underlying numerical
values remain unchanged.
The $L=8$ historical maps are arranged in chronological order to form the
visual input.
Future observations are never included in the rendered input.

For understanding-oriented QA, the queried dynamics channel (inflow or outflow)
is rendered, whereas prediction-oriented QA displays both channels.
The spatial granularity determines the spatial unit queried by the QA task
rather than the resolution of the rendered heatmap.
We consider four granularities:

\begin{itemize}
\item \textbf{Whole (W):} the complete native city grid, with the whole-city
      mean used as the corresponding aggregate value;
\item \textbf{Coarse (C):} regions defined by a $2\times2$ partition of the
      native grid;
\item \textbf{Local (L):} regions defined by a $4\times4$ partition of the
      native grid;
\item \textbf{Fine-grained (F):} individual native-grid cells.
\end{itemize}

For coarse and local QA, region boundaries and region-level mean values are
overlaid on the native-grid heatmaps.
For fine-grained QA, native row--column coordinates are shown and queried cells
are explicitly highlighted.
For whole-city QA, the complete native-grid heatmap is retained and its
whole-city mean is provided.
Thus, all spatial granularities preserve the original city geometry while
providing task-specific spatial references for the VLM.

For multi-city QA, each city is rendered independently at its own native
resolution and presented to the VLM together with the task prompt.
No spatial resizing, cell-level correspondence, or common grid is imposed
across cities.

\subsubsection{QA Taxonomy}

Table~\ref{tab:qa_taxonomy} summarizes the QA families.
Understanding-oriented tasks cover value reading, numerical computation,
pattern reasoning, and cross-city comparison across temporal, spatial, and
joint spatial--temporal settings.
Prediction-oriented tasks extend these grounded capabilities to future trend,
dominant-location, numerical, and dense-map forecasting.

\begin{table*}[t]
\centering
\small
\caption{Urban dynamics QA taxonomy.
W/C/L/F denote whole-city, coarse-region, local-region, and
native-grid granularities.}
\label{tab:qa_taxonomy}

\begin{tabular}{c c p{0.57\textwidth} c}
\toprule
ID & Scope & Task & Levels \\
\midrule

U1 & Single & Temporal sequence reading & W/C/L/F \\
U2 & Single & Temporal difference computation & W/C/L/F \\
U3 & Single & Temporal pattern classification & W/C/L/F \\
U4--U6 & Multi &
Multi-city temporal reading, computation, and comparison &
W/C/L/F \\

\midrule

U7 & Single & Spatial value reading & C/L/F \\
U8 & Single & Spatial difference computation & C/L/F \\
U9 & Single & Dominant spatial-unit identification & C/L/F \\
U10--U12 & Multi &
Multi-city spatial reading, concentration, and comparison &
C/L/F \\

\midrule

U13 & Single & Space--time value reading & C/L/F \\
U14 & Single & Space--time difference computation & C/L/F \\
U15 & Single & Hotspot-movement reasoning & C/L/F \\
U16--U18 & Multi &
Multi-city space--time reading, computation, and comparison &
C/L/F \\

\midrule

P1 & Single & Future trend classification & W/C/L/F \\
P2 & Single & Future dominant-location prediction & C/L/F \\
P3 & Single & Multi-horizon numerical prediction & W/C/L/F \\
P4 & Single & Dense native-grid prediction & F \\
P5--P8 & Multi &
Multi-city counterparts of P1--P4 &
Corresponding \\

\bottomrule
\end{tabular}
\end{table*}

Whole-city granularity is omitted from spatial and joint
spatial--temporal tasks when a single spatial unit would make the associated
reasoning degenerate.

\subsubsection{Target Construction}

Reading tasks derive target values from the underlying historical dynamic arrays.
Computation tasks capture temporal, spatial, or joint space--time differences,
as well as spatial concentration statistics when appropriate.
Pattern-oriented tasks characterize temporal evolution, dominant spatial
activity, or hotspot movement.
Cross-city tasks extend these reasoning operations across multiple cities and
compare the resulting quantities.

To make hotspot concentration comparable across granularities with different
numbers of spatial units, we use the normalized peak-share score
\begin{equation} C = \frac{N \frac{\max_i x_i}{\sum_j x_j} -1}{N-1}, \label{eq:qa_concentration} \end{equation}
where $N$ is the number of spatial units.
We set $C=0$ when the total flow is zero.
Under this definition, uniform activity corresponds to $C=0$, whereas
activity concentrated entirely in one unit corresponds to $C=1$.

For hotspot-movement tasks, tied maximum-flow units are represented by their
centroid rather than by an arbitrarily selected winner.
This avoids introducing artificial motion caused by exact ties.
Other dominant-location tasks use deterministic tie handling to produce
unique targets.

Prediction-oriented QA likewise uses historical-only visual inputs but derives
supervision from the next $K=4$ observations.
P1/P5 classify future trends, P2/P6 predict future dominant spatial units,
P3/P7 supervise multi-horizon inflow and outflow values, and P4/P8 supervise
complete future native-grid tensors.

\subsubsection{Fine-Grained and Multi-City Construction}

Fine-grained sampling is designed to preserve naturally inactive cells while
also covering cells with different levels of activity and temporal variation.
Reference sampling statistics are estimated from training histories, while
cell-selection decisions for prediction-oriented QA depend only on the
available historical window and never on future targets.

Multi-city QA preserves the native geometry of every city.
Coarse and local regions are defined within each city's own native grid, while
fine-grained cells are selected in their respective native coordinate systems.
No cell-level spatial correspondence is assumed across cities.
Multi-city windows are also not required to share the same absolute timestamp.
The resulting construction therefore supports transferable urban reasoning
without requiring spatial resizing, cell-level alignment, or synchronized
events.

\subsubsection{Supervision}

Each QA family contains multiple paraphrased question variants.
Every example contributes token-level language supervision.
Continuous scalar or vector targets additionally activate an auxiliary value
loss, while dense P4/P8 targets activate a native-grid tensor loss.

Flow-valued numerical targets are normalized using statistics estimated
exclusively from the corresponding city's training split, while quantities
that are already dimensionless retain their native scale.
The exact target routing and normalization procedures are provided in the
released implementation.

The auxiliary numerical heads are used only during QA-guided grounding.
After grounding, downstream forecasting uses the resulting VLM
representation, and the QA-specific output heads are no longer required.
Detailed template definitions, sampling rules, target construction, and
rendering procedures are provided in the released implementation.

\subsection{Derivation of Nash-Balanced City Weights}
\label{app:nash_derivation}

For completeness, we derive the city-weight equation used in
Section~\ref{sec:nash_optimization}.
We assume that the feasible set is non-empty, i.e., there exists a direction
$\mathbf{d}\in\mathcal{B}_{\epsilon}$ such that
$\mathbf{g}_c^{\top}\mathbf{d}>0$ for all $c\in\mathcal{C}$.
Define
\begin{equation}
F(\mathbf{d})
=
\sum_{c\in\mathcal{C}}
\log\left(\mathbf{g}_c^{\top}\mathbf{d}\right),
\label{eq:nash_appendix_objective}
\end{equation}
where
\begin{equation}
\mathcal{B}_{\epsilon}
=
\{\mathbf{d}:\|\mathbf{d}\|_2\le\epsilon\}.
\end{equation}
The gradient of $F$ is
\begin{equation}
\nabla_{\mathbf{d}}F(\mathbf{d})
=
\sum_{c\in\mathcal{C}}
\frac{\mathbf{g}_c}
{\mathbf{g}_c^{\top}\mathbf{d}}.
\label{eq:nash_derivative}
\end{equation}

For any feasible $\mathbf{d}$ and $\kappa>1$ such that
$\kappa\mathbf{d}\in\mathcal{B}_{\epsilon}$,
\begin{equation}
F(\kappa\mathbf{d})
=
F(\mathbf{d})
+
|\mathcal{C}|\log\kappa.
\end{equation}
Hence, the objective increases under positive radial scaling, and the optimum
$\mathbf{d}^{*}$ lies on the boundary
$\|\mathbf{d}^{*}\|_2=\epsilon$.

Applying the KKT condition using the equivalent squared-norm constraint
$\frac{1}{2}\|\mathbf{d}\|_2^2\le
\frac{1}{2}\epsilon^2$ gives
\begin{equation}
\sum_{c\in\mathcal{C}}
\frac{\mathbf{g}_c}
{\mathbf{g}_c^{\top}\mathbf{d}^{*}}
=
\lambda\mathbf{d}^{*},
\qquad
\lambda>0.
\label{eq:nash_kkt}
\end{equation}
Therefore,
\begin{equation}
\mathbf{d}^{*}
=
\sum_{c\in\mathcal{C}}
\frac{1}
{\lambda\mathbf{g}_c^{\top}\mathbf{d}^{*}}
\mathbf{g}_c.
\end{equation}
Define
\begin{equation}
\beta_c
=
\frac{1}
{\lambda\mathbf{g}_c^{\top}\mathbf{d}^{*}}
>0.
\label{eq:nash_beta_definition}
\end{equation}
Then
\begin{equation}
\mathbf{d}^{*}
=
\mathbf{G}\boldsymbol{\beta}
=
\sum_{c\in\mathcal{C}}
\beta_c\mathbf{g}_c.
\label{eq:nash_span}
\end{equation}

From Eq.~\ref{eq:nash_beta_definition},
\begin{equation}
\mathbf{g}_c^{\top}\mathbf{d}^{*}
=
\frac{1}{\lambda\beta_c}.
\end{equation}
Substituting
$\mathbf{d}^{*}=\mathbf{G}\boldsymbol{\beta}$ and stacking the resulting
conditions over all cities gives
\begin{equation}
\mathbf{G}^{\top}\mathbf{G}\boldsymbol{\beta}
=
\frac{1}{\lambda}\boldsymbol{\beta}^{-1}.
\end{equation}
Using
$\boldsymbol{\Gamma}=\mathbf{G}^{\top}\mathbf{G}$,
\begin{equation}
\boldsymbol{\Gamma}\boldsymbol{\beta}
=
\frac{1}{\lambda}\boldsymbol{\beta}^{-1}.
\label{eq:nash_scaled_solution}
\end{equation}

We absorb the common positive scale by defining
\begin{equation}
\boldsymbol{\alpha}
=
\sqrt{\lambda}\,\boldsymbol{\beta}.
\end{equation}
It follows that
\begin{equation}
\boldsymbol{\Gamma}\boldsymbol{\alpha}
=
\boldsymbol{\alpha}^{-1},
\end{equation}
which is the city-weight equation used in the main text.
Moreover,
\begin{equation}
\mathbf{G}\boldsymbol{\alpha}
=
\sqrt{\lambda}\,
\mathbf{G}\boldsymbol{\beta}
=
\sqrt{\lambda}\,\mathbf{d}^{*}.
\end{equation}
Thus,
$\mathbf{G}\boldsymbol{\alpha}$ is proportional to the Nash bargaining
direction $\mathbf{d}^{*}$.
Since this common positive scale can be absorbed into the learning rate, we use
$\mathbf{G}\boldsymbol{\alpha}$ as the Nash-balanced shared gradient in
Eq.~\ref{eq:nash_update}.

\subsection{Baselines}\label{baseline_details}
\noindent\textbf{Overview of Baselines}.
We compare \textbf{UrbanBind} with two categories of representative baselines:
(1) \textit{general-purpose and foundation urban models} designed to learn
transferable spatial-temporal representations across heterogeneous urban
scenarios, and (2) \textit{cross-city and language-augmented urban dynamics
models} designed to improve knowledge transfer across cities or incorporate
pretrained language-model knowledge into urban dynamics prediction.
All baselines are evaluated under the same urban dynamics forecasting setting
for consistent comparison.
The \textit{general-purpose and foundation urban models} include
\textbf{UniST}~\cite{yuan2024unist},
\textbf{UrbanGPT}~\cite{li2024urbangpt},
\textbf{UrbanDiT}~\cite{yuan2025urbandit}, and
\textbf{UniFlow}~\cite{yuan2026uniflow}.
The \textit{cross-city and language-augmented urban dynamics models} include
\textbf{RegionTrans}~\cite{wang2019regiontrans},
\textbf{CrossTReS}~\cite{jin2022crosstres},
\textbf{STBaT}~\cite{hao2025stbat}, and
\textbf{PLM-CUP}~\cite{zhou2026plmcup}.

\noindent\textbf{Details of Baselines}.
For all baselines, we use an 8-step historical window to predict the
subsequent 4 steps. NYCTAXI, NYC-BIKE, and BIKECHI are used as source
datasets, while BIKEDC is held out from source training and used only
for cross-city adaptation and evaluation. We preserve the core
architecture and learning mechanism of each method and make only the
necessary modifications to support the common forecasting horizon,
heterogeneous grid sizes, and multi-source setting.

\begin{itemize}

\item \textbf{CrossTReS~\cite{jin2022crosstres}}:
CrossTReS performs selective cross-city transfer by learning
target-aware source-region weights from domain-adapted regional
representations and joint meta-learning. We retain its ST-Net predictor,
consisting of three $3\times3$ residual blocks with 64 channels and a
single-layer LSTM with 128 hidden units, together with its multi-view
regional feature module based on two-layer, two-head GATs with
64-dimensional embeddings, node-level MMD alignment, and edge-level
relation alignment. To extend the original single-source formulation,
we sequentially train a shared prediction and weighting model over the
three source datasets while preserving model parameters and optimizer
states across datasets. The learned weighting mechanism is subsequently
used during few-shot adaptation on BIKEDC.

\item \textbf{PLM-CUP~\cite{zhou2026plmcup}}:
PLM-CUP bridges urban flow and language representations using a
semantic bridge encoder, a LoRA-adapted pretrained language model, and
a task-specific spatio-temporal adapter. We use its Qwen3-0.6B variant
and retain the trend--periodicity decomposition, GDAConv-based spatial
modeling, domain-shift regularization, and temporal calendar features.
To support heterogeneous city grids, we maintain city-specific node
embeddings while sharing the remaining transferable modules. We
sequentially train the shared PLM-CUP components over the three source
datasets with persistent model and optimizer states, and then transfer
the learned model to BIKEDC for few-shot adaptation, freezing the
decomposition modules following the original Phase-2 design.

\item \textbf{RegionTrans~\cite{wang2019regiontrans}}:
RegionTrans transfers knowledge by matching target regions with source
regions exhibiting similar flow patterns and aligning their region-level
representations during target adaptation. We adopt its service-data-based
matching (S-Match) variant and retain the original backbone with two
$5\times5$ ConvLSTM layers with 32 hidden states, followed by BatchNorm
and two $1\times1$ convolutional layers. Since the source and target
datasets come from different calendar periods, region matching is based
on 24-hour flow profiles computed from source training data and the
observed target support set, with each target region matched to the
source region having the highest normalized correlation. We sequentially
train a shared backbone over the three source datasets and, during
BIKEDC adaptation, average the matched-region representation losses from
all source cities and jointly optimize them with the target prediction
loss.

\item \textbf{STBaT~\cite{hao2025stbat}}:
STBaT improves cross-city transfer by correcting regional distribution
imbalance through a Regional Imbalance Acquisition Module (RIAM) and a
Spatio-Temporal Balanced Learning Module (STBLM). We retain its ST-Net
backbone with three 64-channel residual blocks, a single-layer LSTM with
128 hidden units, a 256-dimensional regional representation, and a
feedforward predictor. RIAM estimates regional pattern density and
inter-regional similarity, which guide the density-aware prediction
reweighting and similarity-aware distribution contrastive learning in
STBLM. We jointly train a single model on the three source datasets,
placing sampled source regions in a shared contrastive space and
optimizing their prediction losses together. The resulting
spatio-temporal prediction network is then fine-tuned on the few-shot
BIKEDC support set.

\item \textbf{UniFlow~\cite{yuan2026uniflow}}:
UniFlow learns a unified urban flow model through spatio-temporal
patching, Transformer-based sequence modeling, and Spatio-Temporal
Memory Retrieval Augmentation (ST-MRA). Since all datasets in our
setting are grid-based, we use its grid branch and retain the Conv3D
patching module, encoder--decoder Transformer, and four ST-MRA memories
for time-domain, frequency-domain, time-spatial, and frequency-spatial
patterns. Inflow and outflow are treated as channel-independent
instances with shared model parameters, while dataset-compatible spatial
patching modules accommodate different grid resolutions. We jointly
train one UniFlow model by interleaving batches from the three source
datasets through the same backbone, memory modules, and optimizer, and
then fine-tune the resulting model on BIKEDC for few-shot adaptation.

\item \textbf{UniST~\cite{yuan2024unist}}:
UniST learns transferable spatio-temporal representations through masked
pre-training followed by knowledge-guided prompt learning. We retain its
spatio-temporal patching and Transformer encoder--decoder architecture.
In the first stage, a shared model is jointly pre-trained on the three
source datasets using random, temporal, tube, and block masking. In the
second stage, the pretrained model is augmented with the original prompt
network, which models spatial closeness, spatial hierarchy, temporal
closeness, and temporal periodicity through learnable spatial and
temporal memory pools. Inflow and outflow are processed as
channel-independent instances, and source-city batches are interleaved
through a shared model and optimizer in both stages. The resulting model
is subsequently adapted to BIKEDC using the same prompt-based
forecasting objective.

\item \textbf{UrbanDiT~\cite{yuan2025urbandit}}:
UrbanDiT formulates spatio-temporal forecasting as conditional generation
with a diffusion Transformer and unified prompt learning. We use its
grid-data pipeline with spatio-temporal patching and factorized temporal
and spatial attention, and retain the data-driven temporal, frequency,
and spatial key--value memory pools together with the mask-derived task
prompt. We specialize the original multi-task framework to forward
prediction and treat inflow and outflow as channel-independent
instances with shared model parameters. A single UrbanDiT model is
jointly trained by interleaving batches from the three source datasets,
using rectified-flow denoising on the masked future interval while
keeping the historical observations fixed. The resulting model is then
fine-tuned on the few-shot BIKEDC support set.

\item \textbf{UrbanGPT~\cite{li2024urbangpt}}:
UrbanGPT integrates a spatio-temporal dependency encoder with a language
model by projecting urban dynamics into the LLM representation space.
We retain its gated dilated temporal convolutional encoder, lightweight
alignment module, spatio-temporal historical and forecasting embeddings,
and regression-based prediction head. To keep the LLM-based baseline
within our computational budget, we replace the original Vicuna-7B
backbone with a frozen Qwen2.5-1.5B model while preserving the original
alignment and regression mechanisms. We first pre-train one shared
spatio-temporal encoder on the three source datasets. During subsequent
instruction alignment, both the pretrained encoder and the LLM remain
frozen, while the alignment projector, spatio-temporal embeddings, and
regression head are optimized on the source datasets and subsequently
updated using the few-shot BIKEDC support set.

\end{itemize}

\begin{table*}[t]
\centering
\small
\setlength{\tabcolsep}{8pt}
\renewcommand{\arraystretch}{1.15}
\caption{
Few-shot transfer results on the held-out BIKEDC dataset with
$N_{\mathrm{shot}}\in\{50,100,200\}$ target-city training samples
(MAE/RMSE).
}
\vspace{-2mm}
\label{tab:bikedc_fewshot}
\begin{tabular}{lcccccc}
\toprule
\multirow{2}{*}{Method}
& \multicolumn{2}{c}{$N_{\mathrm{shot}}=50$}
& \multicolumn{2}{c}{$N_{\mathrm{shot}}=100$}
& \multicolumn{2}{c}{$N_{\mathrm{shot}}=200$} \\
\cmidrule(lr){2-3}
\cmidrule(lr){4-5}
\cmidrule(lr){6-7}
& MAE & RMSE
& MAE & RMSE
& MAE & RMSE \\
\midrule

STBaT
& 2.41 & 12.67
& 2.43 & 11.87
& 2.04 & 10.60 \\

CrossTReS
& 2.78 & 12.06
& 2.07 & \textbf{11.37}
& 1.94 & 10.88 \\

PLM-CUP
& 2.93 & 13.21
& 3.35 & 11.61
& 4.14 & 12.06 \\

RegionTrans
& 9.49 & 19.38
& 7.62 & 22.28
& 6.68 & 22.89 \\

UniST
& 3.54 & 13.66
& 2.94 & 12.26
& 2.32 & 10.62 \\

UniFlow
& 3.38 & 13.06
& 3.00 & 12.84
& 2.85 & 11.82 \\

UrbanDiT
& 2.14 & 11.76
& 2.88 & 11.90
& 1.97 & 11.02 \\

UrbanGPT
& 2.67 & \textbf{11.67}
& 2.66 & 11.83
& 2.00 & \textbf{10.59} \\

\midrule
\textbf{UrbanBind}
& \textbf{2.13} & \textbf{11.67}
& \textbf{2.05} & \textbf{11.37}
& \textbf{1.92} & \textbf{10.59} \\

\bottomrule
\end{tabular}
\end{table*}

\section{Additional Experiments}

\subsection{Few-Shot Generalization to an Unseen City}
\label{app:fewshot_generalization}
To further evaluate cross-city generalization, we conduct a held-out-city
experiment on BIKEDC.
All models are first trained on NYCTAXI, BIKECHI, and NYC-BIKE and are then
adapted to the previously unseen BIKEDC dataset using a limited number of
target-city training samples.
We evaluate three few-shot settings,
$N_{\mathrm{shot}}\in\{50,100,200\}$.
Table~\ref{tab:bikedc_fewshot} reports the corresponding MAE and RMSE results.

Across all three settings, UrbanBind demonstrates strong transfer to the unseen
city.
It achieves the lowest MAE for
$N_{\mathrm{shot}}=50$, $100$, and $200$, while obtaining the best or
tied-best RMSE in every setting.
As the number of target-city samples increases from 50 to 200, UrbanBind's MAE
decreases from $2.13$ to $1.92$, showing that it can effectively leverage
additional target-city supervision while remaining competitive under limited
adaptation data.

These results further support the cross-city generalization capability of
UrbanBind.
QA-Guided Spatial-Temporal Knowledge Grounding provides transferable knowledge
of urban dynamics and forecasting tasks, while Multi-City Urban Dynamics
Encoding preserves city-specific native-grid structures and facilitates
cross-city information exchange.
Together with the VLM-conditioned projection and fusion mechanism, these
components enable effective adaptation to an unseen city across different
few-shot training budgets.

\begin{table}[t]
\centering
\small
\setlength{\tabcolsep}{5.2pt}
\renewcommand{\arraystretch}{1.12}
\caption{
Representation analysis across the two UrbanBind training stages and the
VLM--dynamics integration pathway.
For Stage~1 and Stage~2, lower probing errors and higher $R^2$ and Target CKA
indicate more prediction-relevant representations.
For VLM--dynamics integration, CKA measures structural correspondence with the
QA-grounded VLM representation.
}
\vspace{-2mm}
\label{tab:representation_analysis}
\begin{tabular}{llcccc}
\toprule
Analysis
& Representation
& MAE $\downarrow$
& RMSE $\downarrow$
& $R^2$ $\uparrow$
& CKA $\uparrow$ \\
\midrule

\multirow{2}{*}{Stage 1}
& Before grounding: $\mathbf{s}_q^{\mathrm{base}}$
& 0.158
& 0.252
& 0.112
& 0.019 \\

& After grounding: $\mathbf{s}_q^{\mathrm{ground}}$
& \textbf{0.098}
& \textbf{0.163}
& \textbf{0.626}
& \textbf{0.597} \\

\midrule

\multirow{2}{*}{Stage 2}
& Before training: $\mathbf{r}^{\mathrm{init}}$
& 0.090
& 0.149
& 0.702
& 0.429 \\

& After training: $\mathbf{r}^{\mathrm{trained}}$
& \textbf{0.083}
& \textbf{0.129}
& \textbf{0.777}
& \textbf{0.741} \\

\midrule

\multirow{2}{*}{Integration}
& Pre-integration: $\mathbf{s}$ vs.\ $\mathbf{h}_0$
& -- & -- & -- & 0.228 \\

& Post-fusion: $\mathbf{s}$ vs.\ $\mathbf{z}$
& -- & -- & -- & \textbf{0.994} \\

\bottomrule
\end{tabular}

\vspace{1mm}
\begin{minipage}{0.96\linewidth}
\footnotesize
\textit{\textbf{Notes.}}
For Stage~1 and Stage~2, MAE, RMSE, and $R^2$ are obtained using the same
ridge-probe protocol, while Target CKA measures correspondence between the
learned representation and future urban dynamics.
For the integration analysis, CKA is computed directly between the
QA-grounded VLM representation $\mathbf{s}$ and the corresponding
pre-integration or fused representation within the trained model.
\end{minipage}
\end{table}

\subsection{Contribution of VLM-Based Representations}
\label{app:vlm_contribution}

To further investigate the contribution of VLM-based representations,
we evaluate two additional variants.
The \textit{Numerical-only} variant removes VLM conditioning
while retaining the numerical dynamics encoder, cross-city interaction,
dense forecasting decoder, and Nash-balanced optimization.
A lightweight numerical projection replaces the VLM conditioning pathway.
The \textit{2-Layer Transformer} variant replaces the Stage-2 language
backbone with a lightweight two-layer Transformer while retaining
the QA-grounded representations learned in Stage 1.

\begin{table}[t]
\centering
\footnotesize
\setlength{\tabcolsep}{3pt}
\renewcommand{\arraystretch}{1.12}
\caption{Forecasting performance of UrbanBind and lightweight
alternatives. Lower MAE and RMSE indicate better performance.}
\label{tab:numerical_only}
\begin{tabular}{lcccccc}
\toprule
\multirow{2}{*}{Model}
& \multicolumn{2}{c}{NYCTAXI}
& \multicolumn{2}{c}{BIKECHI}
& \multicolumn{2}{c}{NYC-BIKE} \\
\cmidrule(lr){2-3}
\cmidrule(lr){4-5}
\cmidrule(lr){6-7}
& MAE & RMSE & MAE & RMSE & MAE & RMSE \\
\midrule
Numerical-only
& 0.186 & 2.070
& 0.671 & 2.862
& 2.757 & 6.096 \\

Transformer (2L)
& 0.192 & 2.551
& 0.730 & 3.528
& 2.628 & 5.909 \\

\textbf{UrbanBind}
& \textbf{0.169} & \textbf{1.892}
& \textbf{0.649} & \textbf{2.725}
& \textbf{2.540} & \textbf{5.538} \\
\bottomrule
\end{tabular}
\end{table}

As shown in Table~\ref{tab:numerical_only},
UrbanBind achieves the lowest MAE and RMSE across all three datasets.
The numerical-only variant exhibits consistently higher errors,
demonstrating that VLM-based representations provide complementary
information beyond explicit numerical spatial-temporal modeling.
Replacing the Stage-2 language backbone with a lightweight
Transformer also increases forecasting errors, despite retaining
the QA-grounded representations from Stage 1.
Together, these results highlight the contributions of
VLM-based knowledge grounding and the Stage-2 backbone
to accurate multi-city forecasting.

\subsection{Contribution of QA Supervision Categories}
\label{app:qa_ablation}

To examine the contributions of different QA supervision
categories, we conduct two additional Stage-1 ablations:
understanding-only QA (U1--U18) and prediction-only QA
(P1--P8), compared with the full QA configuration.
Table~\ref{tab:qa_ablation} reports the downstream
forecasting performance across three datasets.

\begin{table}[t]
\centering
\small
\setlength{\tabcolsep}{5pt}
\renewcommand{\arraystretch}{1.12}
\caption{Effect of QA supervision categories on
multi-city forecasting performance.}
\label{tab:qa_ablation}
\begin{tabular}{lcccccc}
\toprule
\multirow{2}{*}{QA Supervision}
& \multicolumn{2}{c}{NYCTAXI}
& \multicolumn{2}{c}{BIKECHI}
& \multicolumn{2}{c}{NYC-BIKE} \\
\cmidrule(lr){2-3}
\cmidrule(lr){4-5}
\cmidrule(lr){6-7}
& MAE & RMSE & MAE & RMSE & MAE & RMSE \\
\midrule

Understanding-only
& 0.179 & 1.899
& 0.659 & 2.814
& 2.554 & 5.560 \\

Prediction-only
& 0.178 & 1.984
& 0.651 & 2.796
& 2.549 & 5.621 \\

\textbf{Full QA}
& \textbf{0.169} & \textbf{1.892}
& \textbf{0.649} & \textbf{2.725}
& \textbf{2.540} & \textbf{5.538} \\

\bottomrule
\end{tabular}
\end{table}

Both restricted variants achieve competitive performance,
while full QA supervision consistently yields the lowest
MAE and RMSE across all three datasets.
These results support the complementary roles of
understanding-oriented QA in grounding spatial-temporal
patterns and prediction-oriented QA in adapting the VLM
to forecasting objectives.

\subsection{Additional Grounding and Representation Analysis}
\label{app:representation_analysis}

\noindent\textbf{Task-Wise Spatial-Temporal Knowledge Grounding.}
Tab.~\ref{tab:qa_taskwise} reports test-set cross-entropy (CE) and perplexity
(PPL) across the major QA categories.
The QA-grounded VLM consistently achieves lower CE and PPL than the base VLM
on temporal, spatial, spatial-temporal, and forecasting QA tasks.
This consistent improvement indicates that QA-Guided Spatial-Temporal Knowledge
Grounding enhances the VLM across diverse urban reasoning and forecasting
capabilities rather than benefiting only a specific task type.

\begin{table}[t]
\centering
\small
\setlength{\tabcolsep}{5pt}
\caption{Task-wise analysis of spatial-temporal knowledge grounding on the QA
test set.}
\label{tab:qa_taskwise}
\begin{tabular}{lcccc}
\toprule
QA Category
& Base CE $\downarrow$
& Grounded CE $\downarrow$
& Base PPL $\downarrow$
& Grounded PPL $\downarrow$ \\
\midrule
Temporal Understanding
& 0.560 & \textbf{0.022}
& 1.750 & \textbf{1.023} \\

Spatial Understanding
& 1.052 & \textbf{0.151}
& 2.865 & \textbf{1.163} \\

Spatial-Temporal Understanding
& 1.083 & \textbf{0.048}
& 2.952 & \textbf{1.049} \\

Forecasting QA
& 0.753 & \textbf{0.256}
& 2.124 & \textbf{1.292} \\
\bottomrule
\end{tabular}

\vspace{1mm}
\begin{minipage}{0.98\linewidth}
\footnotesize
\textit{\textbf{Notes.}}
CE and PPL are computed over the target answer tokens on the QA test set.
Forecasting QA aggregates P1--P3 and P5--P7; P4 and P8 are excluded because
their textual responses describe tensor structure, while their dense-map
targets are evaluated separately through numerical prediction metrics.
\end{minipage}
\end{table}

\noindent\textbf{Representation Quality and VLM--Dynamics Integration.}
Tab.~\ref{tab:representation_analysis} analyzes representation quality across
the two training stages and the VLM--dynamics integration pathway.
For Stage~1, the QA-grounded representation
$\mathbf{s}_q^{\mathrm{ground}}$ contains more prediction-relevant information
than the base representation $\mathbf{s}_q^{\mathrm{base}}$, as reflected by
improved probing performance and higher Target CKA.
Stage~2 further improves the contextualized forecasting representation
$\mathbf{r}$, showing that Multi-City Urban Dynamics Encoding and subsequent
VLM--dynamics integration provide complementary information for forecasting.
For the integration pathway, the relatively weak correspondence between the
QA-grounded VLM representation $\mathbf{s}$ and numerical representation
$\mathbf{h}_0$ becomes substantially stronger after the
VLM-Conditioned Multi-Projector and feature-wise gated fusion.
Together with the corresponding ablation results, this suggests that the
integration mechanism incorporates useful numerical dynamics information while
preserving strong correspondence with the QA-grounded VLM representation.

\subsection{Inter-City Gradient Conflicts and Nash-Balanced Optimization}
\label{app:nash_analysis}

To further investigate inter-city optimization conflicts,
we analyze the gradients of city-specific forecasting losses
with respect to shared model parameters using 24 gradient probes.
Table~\ref{tab:gradient_conflicts} reports the mean pairwise
gradient cosine similarity and the proportion of negative
similarities across city pairs.

\begin{table}[t]
\centering
\small
\setlength{\tabcolsep}{8pt}
\renewcommand{\arraystretch}{1.12}
\caption{Pairwise gradient conflicts across cities.}
\label{tab:gradient_conflicts}
\begin{tabular}{lcc}
\toprule
City Pair
& Mean Cosine
& Negative Ratio (\%) \\
\midrule
NYCTAXI--BIKECHI & 0.016 & 50.000 \\
NYCTAXI--NYC-BIKE & -0.035 & 37.500 \\
BIKECHI--NYC-BIKE & -0.020 & 62.500 \\
\bottomrule
\end{tabular}
\end{table}

The frequent negative gradient similarities indicate
conflicting optimization objectives across cities,
motivating the need for balanced multi-city optimization.

We compare Nash-Balanced Optimization with equal weighting
and PCGrad \cite{yu2020pcgrad} using eight gradient probes from a fixed UrbanBind
checkpoint, without parameter updates. PCGrad results are
averaged over 16 random projection orders per probe.
We evaluate the all-city descent ratio, indicating whether
an update provides first-order descent for every city, and
the mean worst-city cosine, measuring alignment with the
least-aligned city gradient.

\begin{table}[!htbp]
\centering
\small
\setlength{\tabcolsep}{9pt}
\renewcommand{\arraystretch}{1.12}
\caption{Comparison of multi-city gradient update directions.}
\label{tab:nash_directions}
\begin{tabular}{lcc}
\toprule
Method
& All-City Descent (\%) $\uparrow$
& Worst-City Cosine $\uparrow$ \\
\midrule
Equal Weighting & 62.500 & 0.212 \\
Nash (Eq.~11) & \textbf{100.000} & \textbf{0.546} \\
PCGrad & \textbf{100.000} & 0.289 \\
\bottomrule
\end{tabular}
\end{table}

As shown in Table~\ref{tab:nash_directions}, both Nash and
PCGrad achieve 100\% all-city descent, while Nash obtains
the highest worst-city cosine (0.546), outperforming PCGrad 
(0.289) and equal weighting (0.212). These results support
Nash's effectiveness in balancing city-wise gradients and
complement the forecasting ablation in
Table~\ref{tab:ablation_urbanbind}.
The analysis compares update directions using the Nash
bargaining reference solution, not separately trained models.

\subsection{UrbanGPT Backbone-Size Comparison}
\label{app:urbangpt_backbone}

To further assess the influence of backbone size on baseline
performance, we additionally evaluate UrbanGPT with a frozen
Qwen2.5-3B backbone, which is closer in size to UrbanBind's
Qwen2.5-VL-3B. We retain UrbanGPT's original spatial-temporal
encoder, alignment mechanism, and forecasting head.
The submitted results use frozen Qwen2.5-1.5B in place of
the original Vicuna-7B due to computational constraints,
as detailed in Appendix~\ref{baseline_details}.

\begin{table}[!htbp]
\centering
\small
\setlength{\tabcolsep}{5pt}
\renewcommand{\arraystretch}{1.12}
\caption{Forecasting performance with different UrbanGPT
backbone sizes.}
\label{tab:urbangpt_backbone}
\begin{tabular}{lcccccc}
\toprule
\multirow{2}{*}{Model}
& \multicolumn{2}{c}{NYCTAXI}
& \multicolumn{2}{c}{BIKECHI}
& \multicolumn{2}{c}{NYC-BIKE} \\
\cmidrule(lr){2-3}
\cmidrule(lr){4-5}
\cmidrule(lr){6-7}
& MAE & RMSE & MAE & RMSE & MAE & RMSE \\
\midrule

UrbanGPT (1.5B)
& 0.176 & 1.930
& 0.725 & 3.352
& 3.386 & 8.064 \\

UrbanGPT (3B)
& 0.173 & 1.939
& 0.692 & 2.985
& 2.802 & 6.969 \\

\textbf{UrbanBind}
& \textbf{0.169} & \textbf{1.892}
& \textbf{0.649} & \textbf{2.725}
& \textbf{2.540} & \textbf{5.538} \\

\bottomrule
\end{tabular}
\end{table}

As shown in Table~\ref{tab:urbangpt_backbone},
UrbanGPT with Qwen2.5-3B generally improves over its
1.5B counterpart, particularly on BIKECHI and NYC-BIKE.
Nevertheless, UrbanBind consistently achieves lower MAE
and RMSE across all three datasets under the closer
backbone-size comparison.
These results provide additional evidence of UrbanBind's
effectiveness beyond differences in backbone size,
although the models differ in modality and computational cost.

\subsection{Few-Shot Robustness Analysis}
\label{app:fewshot_robustness}

To further evaluate the robustness of few-shot adaptation, we repeat BIKEDC support-set sampling with four random seeds for the 100- and 200-shot settings, while keeping the source checkpoint and adaptation training seed fixed.
The 205 labeled validation windows are held separate from
the few-shot training samples and used for model selection.
Table~\ref{tab:fewshot_robustness} reports the mean and
standard deviation of forecasting errors across the four runs.

\begin{table*}[t]
\centering

\begin{minipage}[t]{0.49\textwidth}
\centering
\small
\renewcommand{\arraystretch}{1.12}
\begin{tabular*}{\linewidth}{@{\extracolsep{\fill}}lcc@{}}
\toprule
Model & Backbone & Time / Epoch \\
\midrule
UrbanGPT & Qwen2.5-1.5B & 2.79 h \\
UrbanGPT & Qwen2.5-3B & 9.23 h \\
PLM-CUP & Qwen3-0.6B & 33 min \\
\textbf{UrbanBind} & Qwen2.5-VL-3B & \textbf{8.85 h} \\
\bottomrule
\end{tabular*}
\caption{Per-epoch training time comparison.}
\label{tab:training_efficiency}
\end{minipage}
\hfill
\begin{minipage}[t]{0.49\textwidth}
\centering
\small
\renewcommand{\arraystretch}{1.12}
\begin{tabular*}{\linewidth}{@{\extracolsep{\fill}}lcc@{}}
\toprule
$N_{\mathrm{shot}}$
& MAE $\downarrow$
& RMSE $\downarrow$ \\
\midrule
100 & $2.025 \pm 0.032$ & $11.042 \pm 0.510$ \\
200 & $1.911 \pm 0.077$ & $10.471 \pm 0.661$ \\
\bottomrule
\end{tabular*}
\caption{Robustness to few-shot support-set sampling
on BIKEDC (mean $\pm$ standard deviation).}
\label{tab:fewshot_robustness}
\end{minipage}

\end{table*}


The results show that UrbanBind maintains competitive
forecasting performance across different support-set samples,
with decreasing average errors as the number of target-city
training samples increases.
This analysis further supports the robustness of UrbanBind
under limited target-city supervision.

\subsection{Training Efficiency}
\label{app:training_efficiency}

We compare the per-epoch training time of UrbanBind
with representative LLM-based baselines.
All methods use the same source datasets and
8-to-4 forecasting protocol.
The reported times include training and validation,
with both stages included for UrbanBind.


As shown in Table~\ref{tab:training_efficiency},
UrbanBind requires 8.85 hours per epoch, compared
with 9.23 hours for UrbanGPT with a similarly sized
3B backbone. Despite its additional visual encoding
pathway, UrbanBind maintains comparable training
efficiency while achieving superior forecasting accuracy.

\end{document}